%% file: main.tex
\documentclass[10pt]{article}
\usepackage[T1]{fontenc}
\usepackage[utf8]{inputenc}
\usepackage{mathptmx}
\usepackage[scaled=0.88]{helvet}
\usepackage[margin=1in]{geometry}
\usepackage{amsmath,amssymb}
\usepackage{booktabs,array,tabularx,multirow,threeparttable}
\usepackage{graphicx,float}
\usepackage[font=small,labelfont=bf,skip=5pt]{caption}
\usepackage{enumitem}
\usepackage{xcolor}
\usepackage{tikz}
\usetikzlibrary{arrows.meta,calc}
\usepackage[round,authoryear,sort]{natbib}
\usepackage{microtype}
\usepackage[colorlinks=true,linkcolor=black,citecolor=black,urlcolor=black]{hyperref}
\usepackage{url}
\hypersetup{pdftitle={Detecting Social Bots Without Labeled Bot Accounts: Platform-Neutral, Language-Informed Behavioral Supervision},pdfauthor={Keith Dinga}}

\definecolor{ink}{HTML}{0B0B0B}
\definecolor{inktwo}{HTML}{52514E}
\definecolor{muted}{HTML}{898781}
\definecolor{surf}{HTML}{F6F5F1}
\definecolor{base}{HTML}{C3C2B7}
\definecolor{violet}{HTML}{8D6FD1}
\definecolor{teal}{HTML}{1A8F7D}
\definecolor{amber}{HTML}{B87700}

\renewcommand{\arraystretch}{1.08}

\newcommand{\fox}{fox8-23}
\newcommand{\omni}{\texorpdfstring{\mbox{OMNI-A}}{OMNI-A}}%
\newcommand{\head}[1]{\paragraph{#1}}
\newcommand{\headalone}[1]{\par\addpenalty{-300}\addvspace{1.2ex plus .4ex minus .2ex}\noindent{\normalfont\normalsize\bfseries #1}\par\nobreak}%
\newcolumntype{L}[1]{>{\raggedright\arraybackslash}p{#1}}
\newcolumntype{Y}{>{\raggedright\arraybackslash}X}
\floatstyle{ruled}\newfloat{algorithm}{H}{loa}\floatname{algorithm}{Algorithm}\floatstyle{plain}
\graphicspath{{figs/}}
\makeatletter
\renewcommand\paragraph{\@startsection{paragraph}{4}{\z@}{1.2ex \@plus .4ex \@minus .2ex}{-0.8em}{\normalfont\normalsize\bfseries}}
\renewcommand\section{\@startsection{section}{1}{\z@}{-2.2ex \@plus -.6ex \@minus -.2ex}{1.1ex \@plus .2ex}{\normalfont\large\bfseries}}
\renewcommand\subsection{\@startsection{subsection}{2}{\z@}{-1.7ex \@plus -.5ex \@minus -.2ex}{0.8ex \@plus .2ex}{\normalfont\normalsize\bfseries}}
\renewcommand\@seccntformat[1]{\csname the#1\endcsname.\quad}%
\makeatother
\title{\bfseries Detecting Social Bots Without Labeled Bot Accounts:\\[2pt]
Platform-Neutral, Language-Informed Behavioral Supervision}
\author{Keith Dinga\\[2pt]
Independent Researcher\\
\texttt{keith.dinga@gwu.edu}}
\date{December 2026}

\newlength{\bibnumwidth}
\makeatletter
\AtBeginDocument{\let\numbered@bibitem\bibitem
  \renewcommand\bibitem[2][]{\numbered@bibitem[#1]{#2}\makebox[\bibnumwidth][l]{[\the\c@NAT@ctr]}\ignorespaces}}
\makeatother

\makeatletter\@beginparpenalty=\@M\makeatother
\begin{document}
\maketitle

\input{sec/00_abstract}
\input{sec/01_introduction}
\input{sec/02_related}
\input{sec/03_method}
\input{sec/04_setup}
\input{sec/05_results}
\input{sec/06_robustness}
\input{sec/07_discussion}

\bibliographystyle{plainnat-lastfirst}
\bibliography{refs}

\clearpage
\appendix
\makeatletter\renewcommand\@seccntformat[1]{Appendix~\csname the#1\endcsname.\quad}\@addtoreset{figure}{section}\@addtoreset{table}{section}\makeatother
\setcounter{figure}{0}\setcounter{table}{0}
\renewcommand{\thefigure}{\Alph{section}.\arabic{figure}}\renewcommand{\thetable}{\Alph{section}.\arabic{table}}
\renewcommand{\theHfigure}{\Alph{section}.\arabic{figure}}\renewcommand{\theHtable}{\Alph{section}.\arabic{table}}
\input{sec/A_appendix}
\input{sec/B_appendix}
\input{sec/C_appendix}
\input{sec/D_appendix}
\input{sec/E_appendix}
\input{sec/F_appendix}

\end{document}

%% file: sec/00_abstract.tex
\begin{abstract}
\noindent Social bots have been used to spread misinformation and manipulate online discussion, and bots powered by large language models (LLMs) post human-like content that static classifiers can fail to detect. A dynamic, platform-neutral bot detection method, \omni{}, is developed that integrates transformer-based language modeling with behavioral feature engineering to detect machine-generated text and social bots without relying on externally labeled bot account datasets. A three-part ensemble comprised of logistic regression, a multilayer perceptron (MLP) on TF-IDF, and an MLP on semantic sentence embeddings from a transformer model, trained on the Human--ChatGPT Comparison Corpus (HC3), scores each comment posted by an account. A two-sided threshold converts the share of flagged comments into a derived account label, and the derived labels alone train a platform-specific random forest over behavioral features such as vocabulary diversity, repetition and readability. On held-out accounts with external labels, \omni{} attains an AUC-ROC of 0.963 on Reddit and 0.997 on Twitter (\fox{}), where \omni{} calls 97.7\% of 1,808 accounts correctly. \omni{} is shown to be modular and platform-neutral on the two platforms: the text ensemble is applied to Twitter without retraining, the two limits of the threshold are recalibrated through iterated harvests against the labels of the Twitter dataset, and the forest is refitted on the fields of the new platform.
\end{abstract}

%% file: sec/01_introduction.tex
\section{Introduction}\label{sec:intro}

Twitter bots have become increasingly sophisticated \citep{ferrara2016rise}, and recent research documents social bots powered by large language models (LLMs) \citep{radivojevic2024llms,yang2024anatomy}. The study ``LLMs Among Us: Generative AI Participating in Digital Discourse'', conducted at the University of Notre Dame \citep{radivojevic2024llms}, placed bot accounts built on three LLMs (GPT-4, Llama~2 Chat and Claude~2) among human participants on a customized Mastodon platform and measured how well the participants could tell bot accounts from human accounts. The participants identified the type of an account correctly 42\% of the time, although the participants knew that both bots and humans were present \citep{radivojevic2024llms}. The result indicates that bots built on LLMs can evade detection by human observers. The adoption of generative AI complicates bot detection further: LLMs produce human-like text, and LLM content classifiers have difficulty discriminating the accounts of a Twitter botnet that appears to use ChatGPT from human accounts in the wild \citep{yang2024anatomy}.

The impact of social bots extends beyond misinformation. Social bots have been used to manipulate the stock market \citep{ferrara2016rise}, bot activity has been found in stock microblogs on Twitter \citep{cresci2018fake}, and malicious social bots mislead and manipulate discourse on social media \citep{ferrara2016rise}. The ``dead internet theory'' holds that the internet is ``predominantly populated by AI-generated content'' \citep{walter2025artificial}, which raises concern about the legitimacy of online interactions; by one industry measurement, 49.6\% of all internet traffic in 2023 came from bots \citep{imperva2024badbot}. The detection and mitigation of social bots is a primary motivation for the research of this paper.

This paper presents \omni{}, a modular detection architecture in which the behavioral features of an account are engineered from an analysis of the language of the account, so that detection can adapt to evolving bot behavior. The efficacy of \omni{} rests on two measured properties. First, the training of an \omni{} forest requires no human annotated account: the \omni{} forests trained on 119 harvested Reddit accounts and on 130 harvested Twitter accounts attain an AUC-ROC of 0.963 and 0.997 respectively on held-out accounts with external labels. Second, the forest exceeds the accuracy of the labels that train the forest: 90.8\% of the derived Twitter labels agree with the release labels, and the forest is correct for 97.7\% of the held-out accounts. The novelty of \omni{} lies in the source of the supervision: a text classifier trained on a separate public corpus derives the labels of the account-level classifier.

In this paper, \omni{} is specified step by step, including the harvesting procedure and the intermediate model comparisons, and applied to Twitter (now X) with the trained text ensemble unchanged. Every account of the Twitter data, the \fox{} release \citep{yang2024anatomy,yang2023fox8data}, carries a bot or human label: the bot accounts were identified through heuristics and validated by manual annotation by the authors of the release, and the human accounts were drawn from four earlier collections whose accounts were annotated by humans. The release labels provide an independent reference, absent on Reddit, for the calibration of the labeling rule, for the derived labels and for the forest trained on the derived labels.

\head{Contributions.} The contributions of this paper are the following:
{\makeatletter\@clubpenalty=\@M\makeatother\clubpenalty=10000 \widowpenalty=10000 %
\begin{itemize}[leftmargin=1.5em,itemsep=2pt,topsep=3pt,parsep=0pt]
\item To overcome the limitations of requiring labeled (bot or human) datasets to train bot detection methodologies, \omni{} is developed: a five-step training procedure for account-level bot detection that uses no account label for training (bot or human) (Section~\ref{sec:method}), instantiated on Reddit (Section~\ref{sec:reddit-eval}, Appendix~\ref{app:reddit}).
\item Demonstrating the cross-platform capabilities of \omni{}, a Twitter instantiation of \omni{} is developed with the text ensemble unchanged, and the two limits of the labeling rule recalibrated through iterated harvests; evaluated on 1,808 held-out accounts with release labels (Sections~\ref{sec:tw-harvest} and~\ref{sec:tw-results}).
\end{itemize}}

%% file: sec/02_related.tex
\section{Related Work}\label{sec:related}

\head{Supervised detection and generalization.} BotOrNot and Botometer classify Twitter accounts with supervised models over features of account metadata, content and activity \citep{davis2016botornot,varol2017online}. \citet{varol2017online} report an AUC of 0.95 from a random forest \citep{breiman2001random}, and Botometer v4 is an ensemble of random forests \citep{sayyadiharikandeh2020detection}. \citet{sayyadiharikandeh2020detection} show that supervised learning techniques ``suffer severe performance deterioration when attempting to detect behaviors not observed in the training data''. The ensemble of classifiers specialized per bot class that the same study proposes improves the F1 score on unseen accounts by 56\% on average; retraining the ensemble for a novel bot class requires labeled examples of the novel class.

\head{Reddit.} BotBuster For Everyone \citep{ng2024assembling} is a multi-platform ensemble detector which was utilized to evaluate a Reddit dataset of 667 accounts, 75\% of which are bots. The dataset is comprised of the top 500 ``bad bots'' flagged by Reddit users on the B0tRank community registry (botrank.net), together with the users who reported the bots. \citet[Table~6]{ng2024assembling} report an accuracy of 0.347, a micro F1 of 0.512 and a macro F1 of 0.339 on the Reddit dataset; the three values are the reference point of Section~\ref{sec:reddit-eval}. \citet{sun2026mapping} characterize the Reddit bot population with the bot accounts of two public crowdsourced bot-ranking projects, botranks.com and botrank.net; botrank.net is the address of the B0tRank registry.

\head{Accounts that post machine-generated text.} \citet{yang2024anatomy} document a Twitter botnet of 1,140 accounts that appears to use ChatGPT to generate content and report that the accounts ``can be detected through their coordination patterns,'' while ``current state-of-the-art LLM content classifiers fail to discriminate between them and human accounts in the wild.'' The 1,140 bot accounts and 1,140 human account records are published as the \fox{} dataset \citep{yang2023fox8data}. \citet{yang2024anatomy} also average the scores of a detector of machine-generated text over the tweets of each account; a threshold on the average attains a maximum F1 of 0.84 on \fox{}. \citet{trokhymovych2026adversarial} train text classifiers on paired human and machine-generated messages and average the message scores of each user; the highest user-level AUC of the classifiers on \fox{} is 0.989, and the classifiers operate on message text alone.

\head{Derived supervision.} Weak supervision generates training labels from heuristics and other noisy sources; the Snorkel system denoises the outputs of heuristic labeling functions without access to ground truth \citep{ratner2017snorkel}. \citet{beskow2019name} filter Twitter streams for bot accounts with a random-string detector applied to user names and use the filtered accounts as labeled training data; the labels of \mbox{TwiBot-22} are generated by weak supervision that starts from 1,000 expert-annotated users \citep{feng2022twibot22}. \citet{angluin1988learning} show that a concept can be learned from examples with random classification noise when the noise rate is below one half. \citet{frenay2014classification} survey the effect of label noise on classification. MSM-BD \citep{wu2024msmbd} fuses text, images and user statistics in one classifier trained on labeled accounts. In \omni{}, text and behavior are used in sequence: the text ensemble, trained on a separate corpus of human and ChatGPT text, supplies the derived labels through the flagged share, and a random forest is trained on the behavioral attributes with the derived labels as the only supervision.

%% file: sec/03_method.tex
\section{The \omni{} Methodology}\label{sec:method}

\begin{figure}[H]
\centering
\includegraphics[width=\textwidth]{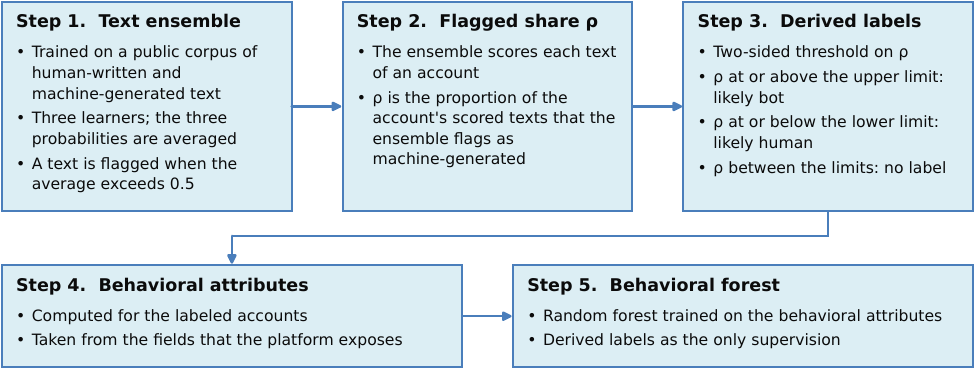}
\caption{The five steps of \omni{}. Steps~1 and~2 act on texts, and Steps~3 to~5 act on accounts. External account labels are used for evaluation and, on Twitter, for the calibration of the two limits of Step~3. Table~\ref{tab:settings} lists the settings of each step on the two platforms.}
\label{fig:framework}
\end{figure}

\omni{} has five steps (Figure~\ref{fig:framework}). (1)~A comment-level ensemble is trained on a public corpus of human-written and machine-generated text. (2)~The ensemble scores each text of an account; the flagged share $\rho$ is the proportion of the account's scored texts that the ensemble flags as machine-generated. (3)~A two-sided threshold on $\rho$ assigns derived labels: likely bot for $\rho$ at or above the upper limit, likely human for $\rho$ at or below the lower limit, and no label for $\rho$ between the two limits. (4)~Behavioral attributes are computed for the labeled accounts from the fields that the platform exposes. (5)~A random forest is trained on the behavioral attributes with the derived labels as the only supervision. External account labels are used for evaluation; on Twitter the release labels are also used to calibrate the two limits of Step~3 (Section~\ref{sec:tw-harvest}). Section~\ref{sec:setup} gives the settings of each step on Reddit and on Twitter.

\begin{algorithm}[H]
\caption*{The five steps of \omni{}: Step~1 is run once, and Steps~2 to~5 are run on each platform. External account labels are used for evaluation and, on Twitter, for the calibration of the two limits of Step~3.}
\small
\begin{tabularx}{\textwidth}{@{}L{1.25cm}Y@{}}
\textbf{Input} & A corpus of human-written and machine-generated texts; the accounts of a platform with their texts and profile fields; an upper limit and a lower limit on the flagged share $\rho$.\\\addlinespace[2pt]
\textbf{Step 1} & The text ensemble is trained on the corpus: a logistic regression on TF-IDF features, a multilayer perceptron (MLP) on TF-IDF features and an MLP on sentence embeddings. The probability of a text is the unweighted average of the three probabilities, and a text is flagged when the average exceeds 0.5.\\\addlinespace[2pt]
\textbf{Step 2} & The ensemble scores each text of an account with at least 50 texts. The flagged share $\rho$ of the account is the proportion of the account's scored texts that the ensemble flags.\\\addlinespace[2pt]
\textbf{Step 3} & An account with $\rho$ at or above the upper limit is labeled likely bot, an account with $\rho$ at or below the lower limit is labeled likely human, and an account with $\rho$ between the two limits receives no label. Likely bots and likely humans are harvested as the training set.\\\addlinespace[2pt]
\textbf{Step 4} & Behavioral attributes are computed for the harvested accounts from the fields that the platform exposes.\\\addlinespace[2pt]
\textbf{Step 5} & A random forest is trained on the behavioral attributes with the derived labels as the only supervision.\\\addlinespace[2pt]
\textbf{Output} & The fitted forest, which assigns the class bot or human to an account of the platform.\\
\end{tabularx}
\end{algorithm}

\head{Step 1: the text ensemble.} Each text is represented by a TF-IDF vector over the 5,000 most frequent unigrams of the training part and by a 384-dimensional sentence embedding from a transformer encoder. Three learners are trained on the Human--ChatGPT Comparison Corpus (HC3; \citealp{guo2023close}): a logistic regression and a multilayer perceptron (MLP) on the TF-IDF vector, and an MLP on the sentence embedding. The ensemble is the unweighted average of the three probabilities, which has no fitted parameter, and a text is flagged when the average exceeds 0.5. On the held-out part of HC3 the ensemble attains an AUC-ROC of 0.994; on the DAIGT V2 dataset \citep{thedrcat2023daigt}, which was withheld from all training, the ensemble attains an accuracy of 0.772 and an AUC-ROC of 0.808. The ensemble was trained once and was applied to Reddit comments and to tweets without retraining. Appendix~\ref{app:ensemble} gives the corpora, the cleaning of the text, the two representations, the comparison of the three learners and the results by class.

\head{Step 2: the flagged share.} The ensemble scores each comment (Reddit) / tweet (Twitter/ X) of an account, and the flagged share $\rho$ is the proportion of the account's scored texts that the ensemble flags as machine-generated. An account is scored if it has at least 50 comments on Reddit and at least 50 scorable tweets on Twitter.

\head{Step 3: the two-sided rule.} A two-sided threshold on $\rho$ assigns the derived labels: likely bot for $\rho$ at or above the upper limit, likely human for $\rho$ at or below the lower limit, and no label for $\rho$ between the two limits. Accounts with $\rho$ between the two limits are excluded from training. The two limits are set on each platform (Table~\ref{tab:settings}): $\rho\ge 15\%$ and $\rho\le 1\%$ on Reddit, and $\rho\ge 4.0\%$ and $\rho=0$ on Twitter, where the two limits were calibrated with the release labels (Section~\ref{sec:tw-harvest}). The labeled accounts that enter the training set form the harvest: 62 suspected bots and 57 control accounts on Reddit, and 65 likely bots and 65 likely humans on Twitter.

\head{Step 4: behavioral attributes.} Behavioral attributes are computed for the harvested accounts from the fields that the platform exposes: 26 features on Reddit and 28 attributes on Twitter. The feature families are lexical diversity, readability, repetition, volume and length, topical breadth, posting cadence, along with profile and network attributes (Appendices~\ref{app:reddit} and~\ref{app:twitter}). The flagged share and every other output of the ensemble are excluded from the 28 Twitter attributes.

\head{Step 5: the account-level forest.} A random forest \citep{breiman2001random} is trained on the behavioral attributes of the harvest with the derived labels as the only supervision: a forest of 300 trees on the 119 Reddit accounts, and a forest of 200 trees with balanced class weights on the 130 Twitter accounts. On Reddit the random forest was selected among three classifiers by 5-fold and 10-fold cross-validation (Appendix~\ref{app:reddit}).

\head{Use of labels.} On both platforms every training label of the forest is a derived label of Step~3. Human annotation of accounts and bot registries are not used in training. External account labels are used for evaluation: the B0tRank registry for the bots of the Reddit test set, and the release labels on Twitter. On Twitter the release labels were also used to calibrate the two limits of Step~3 (Section~\ref{sec:tw-harvest}); apart from the two calibrated limits, the harvest uses no label of the release.

%% file: sec/04_setup.tex
\section{Experimental Setup}\label{sec:setup}

The five steps were run on Reddit in 2025 \citep{dinga2025praxis} and were repeated on Twitter. The ensemble of Step~1, trained on HC3 for the Reddit study, was applied to tweets without retraining. No tweet entered the training of the ensemble, and no Twitter account label entered the training of the forest; the release labels (bot or human) were used to calibrate the two limits of Step~3 (Section~\ref{sec:tw-harvest}) and for evaluation. Table~\ref{tab:settings} lists the settings of each step on the two platforms.

\subsection{Data}\label{sec:tw-data}

\head{Reddit.} The trained ensemble was applied to Reddit accounts sampled through the Reddit API from subreddits with varied topics, and accounts with fewer than 50 comments were excluded. The harvest yielded 62 suspected bots and 57 control accounts, a training set of 119 accounts in which every label is derived from the text ensemble (Appendix~\ref{app:reddit}). The test set holds 1,103 Reddit accounts with at least 50 comments each, none of which is a training account: 703 bot accounts of the B0tRank community registry, the registry from which the Reddit bots of the BotBuster For Everyone evaluation were drawn, and 400 likely-human accounts harvested across 76 subreddits and retained at $\rho\le 1\%$. Reddit offers no official list of human accounts, so the human class of the test set is defined by the linguistic criterion of the training controls. The bot class is labeled by a registry that is independent of this study.

\begin{table}[H]
\centering\small
\caption{The five steps of \omni{} with the settings on the two platforms. Steps~1 and~2 are identical on both platforms, the two limits of Step~3 are calibrated on each platform, Step~4 uses the platform's fields, and Step~5 is fitted to the population. The forest of Step~5 is trained on derived labels alone.}
\label{tab:settings}
\begin{tabularx}{\textwidth}{@{}L{3.1cm}YY@{}}
\toprule
Step & Reddit (Appendix~\ref{app:reddit}) & Twitter, \fox{} (Appendices~\ref{app:twitter} and~\ref{app:calibration})\\
\midrule
1 Text ensemble & HC3 (58,546 human and 26,903 ChatGPT answers); logistic regression on TF-IDF, a multilayer perceptron on TF-IDF and a multilayer perceptron on Sentence-BERT embeddings; the three probabilities are averaged, and a text is flagged above 0.5 & the ensemble trained for Reddit, without retraining\\
2 Flagged share $\rho$ & every comment of the account's history; accounts with at least 50 comments, sampled from subreddits with varied topics & the newest 200 original tweets (no retweets); at least 50 scorable tweets: 1,938 of 2,279 accounts; flagged: 2.57\% of bot tweets, 0.71\% of human tweets\\
3 Derived labels & $\rho\ge 15\%$: suspected bot (62 accounts); $\rho\le 1\%$: control (57 accounts); upper limit from self-identified moderator bots & $\rho\ge 4.0\%$: likely bot (65 accounts); $\rho=0$: likely human (65 accounts); limits calibrated in three stages of iterated harvests (Table~\ref{tab:calibration}); 118 of the 130 labels agree with the release\\
4 Attributes & 26 behavioral features in six families (Figure~\ref{fig:reddit-importance}); topical grouping: subreddit & 11 text attributes (10 are counterparts of Reddit features, Table~\ref{tab:mapping}) and 17 account attributes; topical grouping: hashtag\\
5 Behavioral forest & 300 trees; trained on 119 accounts with derived labels; 5 folds: recall 0.903, AUC-ROC 0.957 & 200 trees, balanced class weights; trained on 130 accounts with derived labels; 5 folds: 128 of 130 calls agree with the release\\
\midrule
Evaluation & 703 B0tRank bots, 400 accounts with $\rho\le 1\%$: AUC-ROC 0.963, accuracy 0.934, macro F1 0.928; 670 bots and 360 controls called correctly & 1,808 accounts outside the harvest, with release labels: AUC-ROC 0.997, accuracy 0.977; flagged share alone: AUC-ROC 0.844, accuracy 0.793\\
\bottomrule
\end{tabularx}
\end{table}

\head{Twitter.} The \fox{} dataset \citep{yang2023fox8data} contains 1,140 accounts of a botnet that appears to use ChatGPT to generate content \citep{yang2024anatomy} and 1,140 human account records from four earlier labeled collections (Table~\ref{tab:fox}), which the release names botometer-feedback \citep{yang2019arming}, gilani-17 \citep{gilani2017bots}, midterm-2018 \citep{yang2020scalable} and varol-icwsm \citep{varol2017online}. Each record holds the account's profile and a sample of the account's most recent tweets (median: 195 tweets). One human account appears in two records; joining the two records without the duplicate gives 2,279 accounts (1,140 bots and 1,139 humans) with 368,028 tweets, 131,215 of which are retweets. The release stores each tweet in the standard form of the Twitter interface, in which a tweet longer than 140 characters is cut at approximately 140 characters; the ensemble scores each tweet as stored. The scoring window of an account consists of the account's newest scorable tweets, up to a maximum of 200. The 1,938 accounts with at least 50 scorable tweets are scored (1,014 bots and 924 humans); the ensemble flags 2.57\% of the window tweets of the bots and 0.71\% of the window tweets of the humans (Appendix~\ref{app:twitter}).

\subsection{Calibration of the two limits on Twitter}\label{sec:tw-harvest}

\begin{figure}[H]
\centering
\includegraphics[width=\textwidth]{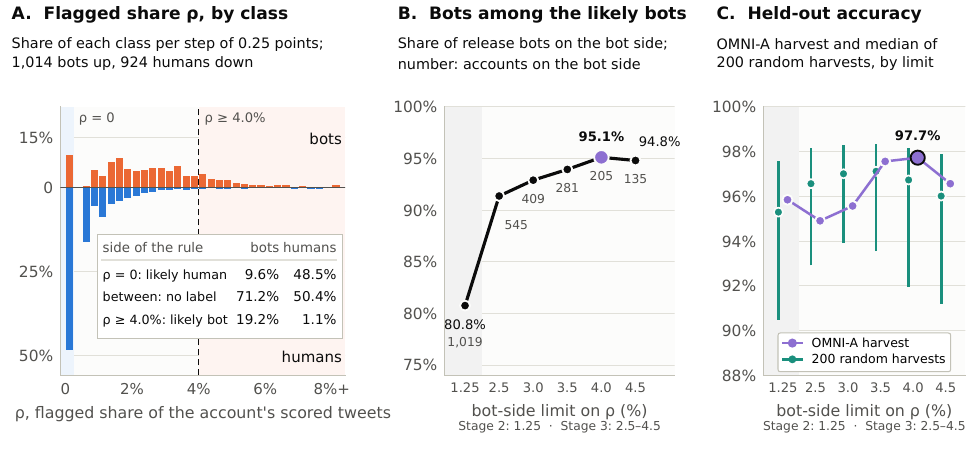}
\caption{Step 3 on Twitter. A. Flagged share $\rho$ of the 1,938 scored accounts by class, with the two limits of the calibrated rule and the share of each class on the three sides of the rule; values of 8\% and above are collected in the last bar. B. Share of release bots among the accounts on the bot side of the rule for the six pairs of limits with a harvest in Table~\ref{tab:calibration}, with the number of accounts on the bot side. C. Accuracy on the scored accounts outside the harvest for the \omni{} harvest and for 200 random harvests per pair (median, with a bar from the 5th to the 95th percentile). In B and C the pair on the shaded band is the first calibration of Stage~2 (human-side limit of 1\%), and the other five pairs are the pairs of Stage~3 (human-side limit of $\rho=0$). The pair of Stage~1 leaves no account on the bot side and is absent from B and C.}
\label{fig:tw-rho}
\end{figure}

The two limits of the rule were calibrated on Twitter in three stages of iterated harvests, in which the numbers of bots and of humans on each side of the rule were read from the release labels (Appendix~\ref{app:calibration}, Table~\ref{tab:calibration}). In the first stage the limits of the Reddit study, $\rho\ge 15\%$ and $\rho\le 1\%$, returned no likely bot, and it was determined that the highest flagged share among the 1,938 scored Twitter accounts is 12.1\%. In the second stage, the first calibration, the bot-side limit was set to 1.25\% with the human-side limit at 1\%; 80.8\% of the 1,019 accounts on the bot side are bots. In the third stage the human-side limit was lowered to $\rho=0$, and the bot-side limit was raised from 2.5\% to 4.5\% in steps of 0.5 percentage points (Figure~\ref{fig:tw-rho}, B and C).

Based on the iterative results, the limit of 4.0\% was taken as the optimum, and the pair $\rho=0$ and $\rho\ge 4.0\%$ was adopted: among the six pairs with a harvest in Table~\ref{tab:calibration} this pair has the highest share of bots on the bot side, and the \omni{} harvest attains the highest accuracy (97.7\%) and the highest AUC-ROC (0.997) on the accounts outside the harvest. \omni{} calls 53 of the 858 humans outside the harvest a bot under the first calibration (6.2\%) and 17 of the 867 humans outside the harvest under the adopted pair (2.0\%). The adopted limits label 750 of the 1,938 scored accounts (205 likely bots and 545 likely humans) and leave 1,188 accounts unlabeled (the accounts that exist between 0 and 4\%); 85.7\% of the 750 labels agree with the bot/ human labels (Figure~\ref{fig:tw-rho}, A).

The harvest size was fixed in advance at 65 accounts per class to be similar in size to the Reddit training set that holds 62 suspected bots and 57 control (likely human) accounts. Accounts were scanned in a fixed random order until 65 likely bots and 65 likely humans had been found; the 65th likely human was found at the 268th account and the 65th likely bot at the 769th account. Of the 65 likely bots, 63 are bots of the release, and of the 65 likely humans, 55 are humans of the release (Table~\ref{tab:fox}); the rule's label is therefore correct for 118 of the 130 accounts (90.8\%; Wilson 95\% interval 84.6\% to 94.6\%). Apart from the two calibrated limits, the harvest uses no label of the release.

%% file: sec/05_results.tex
\section{Results}\label{sec:results}

\subsection{Reddit}\label{sec:reddit-eval}

The forest assigns 670 of the 703 registry bots to the bot class and 360 of the 400 control accounts to the human class (panels~B and~C of Figure~\ref{fig:reddit-account}); the class that the forest assigns to an account is referred to below as the forest's call. The calls give an accuracy of 0.934, a precision of 0.944, a recall of 0.953, an F1 of 0.948, a macro F1 of 0.928 and an AUC-ROC of 0.963. A published reference point for accounts of the B0tRank registry is BotBuster For Everyone on the reddit-2022 set (Table~\ref{tab:reddit-botbuster}): an accuracy of 0.347, a micro F1 of 0.512 and a macro F1 of 0.339 \citep{ng2024assembling}. The two evaluations differ in the test population, in the construction of the human class and in the inputs available to each system; the reference values are given for context. Appendix~\ref{app:reddit} gives the harvest, the 26 features, the selection of the classifier and the decision thresholds of the 15 highest-ranked features.

\begin{table}[H]
\centering\small
\caption{Reddit: \omni{} on the 1,103 held-out accounts (703 B0tRank bots and 400 control accounts) and BotBuster For Everyone on the reddit-2022 set of 667 accounts, 75\% of which are bots \citep{ng2024assembling}. A dash marks a measure that the source does not report. The two test sets potentially differ in the bot accounts and in the construction of the human class. The highest value of each column is in bold.}
\label{tab:reddit-botbuster}
\begin{tabular}{@{}lrrrrrr@{}}
\toprule
Detector and test set & Accuracy & Precision & Recall & F1 & Macro F1 & AUC-ROC\\
\midrule
\omni{} (1,103 held-out accounts) & \textbf{0.934} & \textbf{0.944} & \textbf{0.953} & \textbf{0.948} & \textbf{0.928} & \textbf{0.963}\\
BotBuster For Everyone (reddit-2022) & 0.347 & --- & --- & 0.512 & 0.339 & ---\\
\bottomrule
\end{tabular}
\end{table}

\subsection{Twitter}\label{sec:tw-results}

A random forest of 200 trees with balanced class weights was trained on the 130 harvested accounts, with the derived label as the class. The Flesch attribute is undefined for accounts with fewer than ten window tweets that Twitter tags as English (10 of the 130 accounts); undefined values were replaced by the training median. The forest was assessed on the training accounts by stratified 5-fold cross-validation, and the forest fitted on all 130 accounts was applied unchanged to every other account of the release. Forests of 100, 300 and 500 trees give held-out accuracies of 97.7\%, 97.7\% and 97.9\%; the forest of 200 trees gives 97.7\%.

\head{Training accounts.} In cross-validation the forest's call equals the derived label for 116 of the 130 accounts (89.2\%). Against the release labels, the same calls are correct for 128 accounts (98.5\%; Wilson 95\% interval 94.6\% to 99.6\%): the call is bot for 72 of the 73 bots and human for 56 of the 57 humans.

\begin{figure}[H]
\centering
\includegraphics[width=\textwidth]{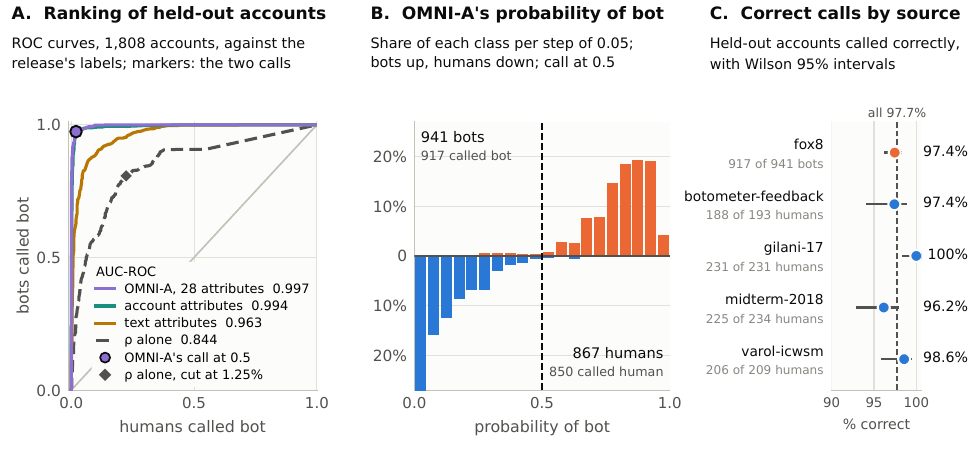}
\caption{\omni{} on the 1,808 held-out Twitter accounts. A. ROC curves of \omni{} (the forest on all 28 attributes), of forests restricted to the account attributes and to the text attributes, and of $\rho$; the markers give the call of \omni{} at 0.5 and the cut of $\rho$ at 1.25\%. B. The probability of bot that \omni{} assigns, by class. C. Share of correct calls by source collection, with Wilson 95\% intervals; the dashed line is the share over all 1,808 accounts.}
\label{fig:tw-forest}
\end{figure}

\head{Held-out accounts.} The 1,808 scored accounts outside the harvest (the 1,938 scored accounts less the 130 harvested accounts; 941 bots and 867 humans) took no part in the training of the forest and are evaluated without a filter on $\rho$ (Table~\ref{tab:tw-heldout}, Figure~\ref{fig:tw-forest}). The call of \omni{} is bot for 917 of the 941 bots and human for 850 of the 867 humans: an accuracy of 97.7\% (95\% interval 96.9\% to 98.3\%) and an AUC-ROC of 0.997 (95\% interval 0.994 to 0.998). Intervals of an accuracy are Wilson 95\% intervals; intervals of an AUC-ROC are percentile intervals of 2,000 bootstrap resamples drawn within class. Twenty forests refitted with other random seeds give accuracies between 97.5\% and 98.0\%. The share of correct calls is 97.4\% for the bots and between 96.2\% and 100\% for the humans of the four source collections. The forest is correct for 98.9\% of the 95 held-out accounts that the rule mislabels and for 97.5\% of the 1,188 accounts that the rule leaves unlabeled. On the same 1,808 accounts the flagged share alone attains an AUC-ROC of 0.844 and, with a cut at 1.25\%, the cut with the largest Youden's $J$ \citep{youden1950index}, an accuracy of 79.3\%.

\begin{table}[H]
\centering\small
\caption{Twitter: the 1,808 scored accounts outside the harvest, evaluated against the release labels. Precision, recall and F1 refer to the bot class; specificity is the share of humans called human, and MCC is the Matthews correlation coefficient \citep{matthews1975comparison}. The flagged share alone is cut at 1.25\%, the cut with the largest Youden's $J$. A dash marks a measure that is not defined for a yes/no rule. The highest value of each column is in bold.}
\label{tab:tw-heldout}
\begin{tabular}{@{}lrrrrrrr@{}}
\toprule
Call ``bot'' made by & Accuracy & Precision & Recall & Specificity & F1 & MCC & AUC-ROC\\
\midrule
\omni{} (forest, 28 attributes) & \textbf{0.977} & 0.982 & \textbf{0.974} & 0.980 & \textbf{0.978} & \textbf{0.955} & \textbf{0.997}\\
Forest, 17 account attributes & 0.969 & 0.976 & 0.964 & 0.975 & 0.970 & 0.938 & 0.994\\
Forest, 11 text attributes & 0.890 & 0.870 & 0.927 & 0.850 & 0.898 & 0.781 & 0.963\\
Flagged share alone, $\rho\ge 1.25\%$ & 0.793 & 0.797 & 0.808 & 0.776 & 0.802 & 0.584 & 0.844\\
\omni{} and flagged share agree & 0.886 & \textbf{0.989} & 0.789 & \textbf{0.991} & 0.878 & 0.790 & ---\\
\bottomrule
\end{tabular}
\end{table}

\head{Attribute groups and decision rules.} A forest trained on the 17 account attributes alone, none of which is computed from text scored by the ensemble, attains an accuracy of 96.9\% and an AUC-ROC of 0.994. A forest trained on the 11 text attributes alone attains 89.0\% and 0.963. When the \omni{} forest and the flagged bot threshold of $\rho\ge 1.25\%$ are evaluated in tandem, precision rises from 98.2\% to 98.9\%, the number of humans called a bot falls from 17 to 8; however, recall falls to 78.9\%.

\head{Other accounts.} The 341 accounts with fewer than 50 scorable tweets receive no $\rho$. With the text attributes set to the training medians, the forest is correct for 72.1\% of the 341 accounts (AUC-ROC 0.884). Over the whole release of 2,279 accounts, with every account called by a forest that was not trained on the account, the accuracy is 93.9\% and the AUC-ROC is 0.989. The accuracy over the whole release combines the 1,808 held-out accounts (97.7\% correct), the 130 training accounts in cross-validation (98.5\%) and the 341 accounts without $\rho$ (72.1\%): 2,141 of the 2,279 accounts are called correctly.

\head{Leading attributes.} The account attributes carry 67.8\% of the forest's importance, and the text attributes carry 32.2\%; the number of statuses per day ranks first. Appendix~\ref{app:twitter} gives the 28 attributes and the 15 highest-ranked attributes (Figure~\ref{fig:tw-importance}).

\clearpage
\subsection{Comparison with published results on fox8-23}\label{sec:comparison}

\begin{figure}[H]
\centering
\includegraphics[width=0.93\textwidth]{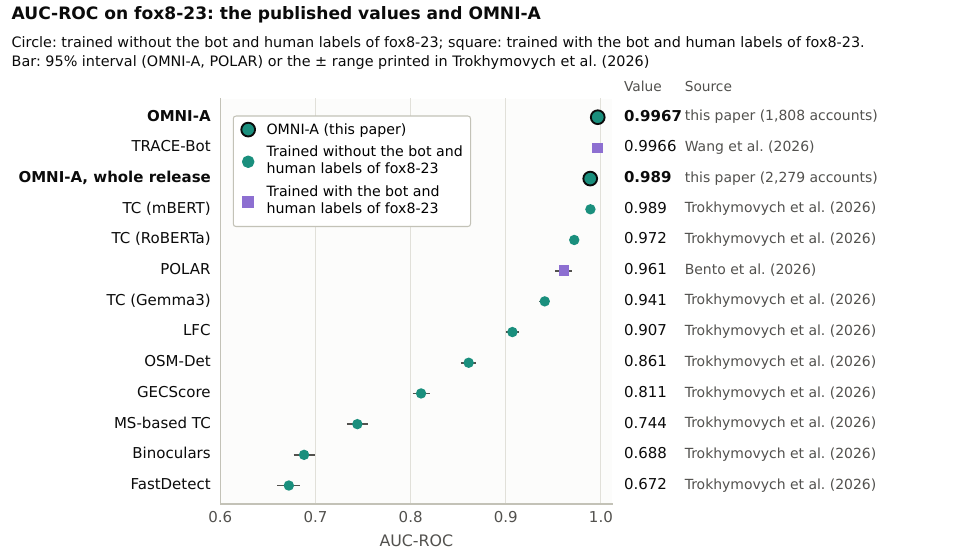}%
\caption{AUC-ROC on \fox{} of the 13 rows of Table~\ref{tab:published} that carry an AUC-ROC, ordered from the highest to the lowest value. \omni{} on the 1,808 held-out accounts is given to four decimals, and \omni{} on the whole release (0.9888 in Table~\ref{tab:published}) to three decimals, the precision of the values of \citet{trokhymovych2026adversarial}; at the equal value of 0.989 the row of \omni{} stands first. Every other value is quoted as reported in the source.}
\label{fig:published-auc}
\end{figure}

Table~\ref{tab:published} provides the results of \omni{} on the \fox{} dataset, along with the results of contemporary bot detection methodologies on the same dataset. Figure~\ref{fig:published-auc} orders the rows of Table~\ref{tab:published} that carry an AUC-ROC; Appendix~\ref{app:published} describes both Table~\ref{tab:published} and Figure~\ref{fig:published-auc}.

\begin{table}[H]
\centering\scriptsize\setlength{\tabcolsep}{2.5pt}\renewcommand{\arraystretch}{1}
\caption{Published results on \fox{} and \omni{}. First part (left panel): methods trained without the bot and human labels of \fox{}. Second part (right panel): methods trained with the bot and human labels of \fox{}. The heading of each group names the source of the values. Each value is quoted as reported in the source: a value reported in percent is written as a fraction with the decimals of the source, and a value reported as mean and standard deviation over seeds is represented by the mean. The values of \omni{} are given to four decimals. Precision, recall and F1 of \omni{} refer to the bot class. The method names follow the sources; a method that a source leaves unnamed is described in a few words. The tested accounts differ between the sources.}
\label{tab:published}
\begin{tabular}{@{}lrrrrr@{\hspace{10pt}}lrrrrr@{}}
\toprule
\multicolumn{6}{@{}l@{\hspace{10pt}}}{\textbf{Trained without the bot and human labels of \fox{}}} & \multicolumn{6}{l@{}}{\textbf{Trained with the bot and human labels of \fox{}}}\\
\cmidrule(r{10pt}){1-6}\cmidrule{7-12}
Method & Acc. & Prec. & Rec. & F1 & AUC & Method & Acc. & Prec. & Rec. & F1 & AUC\\
\midrule
\multicolumn{6}{@{}l@{\hspace{10pt}}}{\emph{This paper; \omni{}, trained on 130 accounts with derived labels}$^{a}$} & \multicolumn{6}{l@{}}{\emph{\citet{wang2026tracebot}, Table~II and Section~IV.G;}}\\
\hspace{0.4em}\omni{} (1,808 held-out accounts)$^{b}$ & \textbf{0.9773} & \textbf{0.9818} & \textbf{0.9745} & \textbf{0.9781} & \textbf{0.9967} & \multicolumn{6}{l@{}}{\hspace{1.2em}\emph{random split into 60\% training, 20\% validation and 20\% test}}\\
\hspace{0.4em}\omni{}, whole release (2,279) & 0.9394 & 0.9434 & 0.9351 & 0.9392 & 0.9888 & \hspace{0.4em}TRACE-Bot\textsuperscript{\citenum{wang2026tracebot}} & 0.9846 & 0.9825 & 0.9868 & \textbf{0.9847} & ---\\
\multicolumn{6}{@{}l@{\hspace{10pt}}}{\emph{\citet{trokhymovych2026adversarial}, Table~3; user-level AUC-ROC}} & \hspace{0.4em}TRACE-Bot, hyperparameter study\textsuperscript{\citenum{wang2026tracebot},\textit{j}} & 0.9803 & --- & --- & 0.9804 & \textbf{0.9966}\\
\hspace{0.4em}TC (mBERT)\textsuperscript{\citenum{trokhymovych2026adversarial},\textit{c}} & --- & --- & --- & --- & 0.989 & \hspace{0.4em}CACL\textsuperscript{\citenum{chen2024cacl}} & 0.9803 & 0.9784 & 0.9826 & 0.9806 & ---\\
\hspace{0.4em}TC (RoBERTa)\textsuperscript{\citenum{trokhymovych2026adversarial},\textit{c}} & --- & --- & --- & --- & 0.972 & \hspace{0.4em}BotRGCN$_{2}$\textsuperscript{\citenum{feng2021botrgcn}} & 0.9737 & 0.9587 & 0.9858 & 0.9721 & ---\\
\hspace{0.4em}TC (Gemma3)\textsuperscript{\citenum{trokhymovych2026adversarial},\textit{c}} & --- & --- & --- & --- & 0.941 & \hspace{0.4em}Arin et al.\textsuperscript{\citenum{arin2023deep}} & 0.9627 & 0.9451 & 0.9825 & 0.9634 & ---\\
\hspace{0.4em}LFC\textsuperscript{\citenum{trokhymovych2026adversarial},\textit{c}} & --- & --- & --- & --- & 0.907 & \hspace{0.4em}Mou et al.\textsuperscript{\citenum{mou2020malicious}} & 0.9620 & 0.9489 & 0.9766 & 0.9625 & ---\\
\hspace{0.4em}OSM-Det\textsuperscript{\citenum{sun2025aigt}} & --- & --- & --- & --- & 0.861 & \hspace{0.4em}SEBot\textsuperscript{\citenum{yang2024sebot}} & 0.9342 & 0.9360 & 0.9435 & 0.9398 & ---\\
\hspace{0.4em}GECScore\textsuperscript{\citenum{wu2025gecscore}} & --- & --- & --- & --- & 0.811 & \hspace{0.4em}BotMoE\textsuperscript{\citenum{liu2023botmoe}} & 0.9320 & 0.9218 & 0.9492 & 0.9353 & ---\\
\hspace{0.4em}MS-based TC\textsuperscript{\citenum{macko2025multisocial},\textit{d}} & --- & --- & --- & --- & 0.744 & \hspace{0.4em}LMBot\textsuperscript{\citenum{cai2024lmbot}} & 0.8969 & 0.9103 & 0.8826 & 0.8962 & ---\\
\hspace{0.4em}Binoculars\textsuperscript{\citenum{hans2024binoculars}} & --- & --- & --- & --- & 0.688 & \hspace{0.4em}BotRGCN$_{12}$\textsuperscript{\citenum{feng2021botrgcn}} & 0.8947 & 0.8178 & 0.9953 & 0.8979 & ---\\
\hspace{0.4em}FastDetect\textsuperscript{\citenum{bao2024fastdetectgpt}} & --- & --- & --- & --- & 0.672 & \hspace{0.4em}Pasricha et al.\textsuperscript{\citenum{pasricha2019detecting}} & 0.8202 & 0.8687 & 0.7544 & 0.8075 & ---\\
\multicolumn{6}{@{}l@{\hspace{10pt}}}{\emph{\citet{qiao2026mgdil}, Table~I;}} & \hspace{0.4em}BotRGCN$_{1}$\textsuperscript{\citenum{feng2021botrgcn}} & 0.6754 & 0.5894 & 0.9953 & 0.7404 & ---\\
\multicolumn{6}{@{}l@{\hspace{10pt}}}{\hspace{1.2em}\emph{training on 13 earlier datasets, means of five seeds, macro-averaged F1}$^{e}$} & \hspace{0.4em}BotDGT\textsuperscript{\citenum{he2024botdgt}} & 0.5575 & 0.7175 & 0.5395 & 0.4303 & ---\\
\hspace{0.4em}MGDIL (Meta-Summary)\textsuperscript{\citenum{qiao2026mgdil}} & 0.9642 & --- & --- & 0.9413 & --- & \hspace{0.4em}BotRuler\textsuperscript{\citenum{hui2020botslayer}} & 0.5424 & 0.5223 & \textbf{0.9990} & 0.6860 & ---\\
\hspace{0.4em}MGDIL (MetaData)\textsuperscript{\citenum{qiao2026mgdil}} & 0.9045 & --- & --- & 0.8725 & --- & \hspace{0.4em}UnDBot\textsuperscript{\citenum{peng2024undbot}} & 0.5197 & 0.5101 & 0.9982 & 0.6752 & ---\\
\hspace{0.4em}RoBERTa\textsuperscript{\citenum{qiao2026mgdil},\textit{f}} & 0.8935 & --- & --- & 0.7986 & --- & \multicolumn{6}{l@{}}{\emph{\citet{dipaolo2025bothash}, Table~3; comparison with the state of the art}$^{k}$}\\
\hspace{0.4em}MLP + RoBERTa\textsuperscript{\citenum{qiao2026mgdil},\textit{f}} & 0.8221 & --- & --- & 0.5334 & --- & \hspace{0.4em}BotHash\textsuperscript{\citenum{dipaolo2025bothash}} & \textbf{0.9897} & \textbf{0.9969} & 0.9819 & 0.9839 & ---\\
\hspace{0.4em}DeepSeek-V3.2\textsuperscript{\citenum{deepseek2025v32}} & 0.8001 & --- & --- & 0.5687 & --- & \hspace{0.4em}SGBot\textsuperscript{\citenum{yang2020scalable}} & 0.9780 & 0.9846 & 0.9777 & 0.9808 & ---\\
\hspace{0.4em}LoRA-Finetune (Meta-Summary)\textsuperscript{\citenum{hu2022lora}} & 0.7586 & --- & --- & 0.7041 & --- & \hspace{0.4em}Kudugunta and Ferrara\textsuperscript{\citenum{kudugunta2018deep}} & 0.9728 & 0.9905 & 0.9618 & 0.9759 & ---\\
\hspace{0.4em}MLP\textsuperscript{\citenum{qiao2026mgdil},\textit{f}} & 0.5447 & --- & --- & 0.5236 & --- & \hspace{0.4em}Efthimion et al.\textsuperscript{\citenum{efthimion2018supervised}} & 0.8596 & 0.8193 & 0.9694 & 0.8881 & ---\\
\hspace{0.4em}GPT-5.4-nano\textsuperscript{\citenum{qiao2026mgdil},\textit{f}} & 0.3953 & --- & --- & 0.3938 & --- & \multicolumn{6}{l@{}}{\emph{\citet{dipaolo2025image}, Table~1;}}\\
\hspace{0.4em}LoRA-Finetune (MetaData)\textsuperscript{\citenum{hu2022lora}} & 0.3616 & --- & --- & 0.3486 & --- & \multicolumn{6}{l@{}}{\hspace{1.2em}\emph{random split into 60\% training, 20\% validation and 20\% test}}\\
\hspace{0.4em}Decision Tree\textsuperscript{\citenum{qiao2026mgdil},\textit{f}} & 0.3569 & --- & --- & 0.3566 & --- & \hspace{0.4em}Digital DNA images, ResNet50\textsuperscript{\citenum{dipaolo2025image}} & 0.9275 & 0.9294 & 0.9258 & 0.9298 & ---\\
\hspace{0.4em}SVM\textsuperscript{\citenum{qiao2026mgdil},\textit{f}} & 0.3124 & --- & --- & 0.3092 & --- & \multicolumn{6}{l@{}}{\emph{\citet{bento2026polar};}}\\
\hspace{0.4em}AdaBoost\textsuperscript{\citenum{qiao2026mgdil},\textit{f}} & 0.2749 & --- & --- & 0.2673 & --- & \multicolumn{6}{l@{}}{\hspace{1.2em}\emph{logistic regression, stratified 5-fold cross-validation, out-of-fold predictions}}\\
\hspace{0.4em}Random Forest\textsuperscript{\citenum{qiao2026mgdil},\textit{f}} & 0.2485 & --- & --- & 0.2343 & --- & \hspace{0.4em}POLAR\textsuperscript{\citenum{bento2026polar}} & --- & --- & --- & --- & 0.961\\
\multicolumn{6}{@{}l@{\hspace{10pt}}}{\emph{\citet{yang2024anatomy}; account-level score of the classifier}$^{g}$} & \multicolumn{6}{l@{}}{}\\
\hspace{0.4em}OpenAI AI text classifier\textsuperscript{\citenum{openai2023classifier}} & --- & --- & --- & 0.84 & --- & \multicolumn{6}{l@{}}{}\\
\multicolumn{6}{@{}l@{\hspace{10pt}}}{\emph{\citet{dipaolo2025bothash}, Table~5;}} & \multicolumn{6}{l@{}}{}\\
\multicolumn{6}{@{}l@{\hspace{10pt}}}{\hspace{1.2em}\emph{labeled reference set from the dataset in parentheses}$^{h}$} & \multicolumn{6}{l@{}}{}\\
\hspace{0.4em}BotHash (Cresci-15)\textsuperscript{\citenum{dipaolo2025bothash}} & 0.7483 & 0.7162 & 0.8236 & 0.7662 & --- & \multicolumn{6}{l@{}}{\leaders\hrule height -0.5pt depth 0.9pt\hfill\kern0pt}\\
\hspace{0.4em}BotHash (Cresci-18)\textsuperscript{\citenum{dipaolo2025bothash}} & 0.7241 & 0.6542 & 0.9526 & 0.7757 & --- & \multicolumn{6}{l@{}}{Acc.: accuracy; Prec.: precision; Rec.: recall; AUC: AUC-ROC.}\\
\hspace{0.4em}BotHash (Cresci-17)\textsuperscript{\citenum{dipaolo2025bothash}} & 0.6978 & 0.7792 & 0.5543 & 0.6478 & --- & \multicolumn{6}{l@{}}{Superscript number: number, in the References, of the work that the source}\\
\hspace{0.4em}BotHash (Twibot-22)\textsuperscript{\citenum{dipaolo2025bothash}} & 0.6043 & 0.5956 & 0.6526 & 0.6228 & --- & \multicolumn{6}{l@{}}{cites for the method.}\\
\multicolumn{6}{@{}l@{\hspace{10pt}}}{\emph{\citet{allegrini2025deciphering}, Table~3;}} & \multicolumn{6}{l@{}}{Superscript letter: note~$a$ to~$k$ of Appendix~\ref{app:published}.}\\
\multicolumn{6}{@{}l@{\hspace{10pt}}}{\hspace{1.2em}\emph{rule-based classification of digital DNA sequences}$^{i}$} & \multicolumn{6}{l@{}}{Bold: the highest value of each column of each part.}\\
\hspace{0.4em}Digital DNA, sequence alignment\textsuperscript{\citenum{allegrini2025deciphering}} & 0.80 & --- & --- & 0.83 & --- & \multicolumn{6}{l@{}}{Dash: a measure that a source does not report.}\\
\bottomrule
\end{tabular}
\end{table}

\subsection{The fitted \omni{} forest on other Twitter releases}\label{sec:scope}

The fitted \omni{} forest of Sections~\ref{sec:tw-results} and~\ref{sec:analysis} was applied, without refitting and without recalibration, to twelve other labeled Twitter releases dated 2011 to 2022 (Table~\ref{tab:cross}).

\begin{table}[H]
\centering\small
\caption{\looseness=-1 The \omni{} forest of Section~\ref{sec:tw-results}, applied unchanged to other labeled Twitter releases, ordered from the highest to the lowest AUC-ROC. Three releases hold a single class and are scored in pairs: the bots of botwiki-2019 and the bots of political-bots-2019 are each paired with the humans of verified-2019. Rows with account and text attributes hold the accounts with at least 50 scorable tweets (for TwiBot-22, among the first 250,000 accounts of the release). Intervals of the AUC-ROC are percentile intervals of bootstrap resamples drawn within class: 2,000 resamples for \fox{} (Section~\ref{sec:tw-results}) and 1,000 resamples for the other releases. The last column gives the AUC-ROC of the forest of the first calibration (likely human at $\rho\le 1\%$, likely bot at $\rho\ge 1.25\%$) on the same accounts.}
\label{tab:cross}
\setlength{\tabcolsep}{5pt}
\begin{threeparttable}
\begin{tabular}{@{}llrrlr@{}}
\toprule
Release & Attributes & Bots & Humans & AUC-ROC & First\\
 & & & & (95\% interval) & calibration\\
\midrule
\fox{}, held out & account, text & 941 & 867 & 0.997 (0.994--0.998) & 0.994\\
\midrule
cresci-2017 & account & 5,912 & 1,083 & 0.883 (0.870--0.895) & 0.834\\
botwiki-2019 & account & 698 & 1,987 & 0.878 (0.862--0.891) & 0.860\\
midterm-2018 & account & 42,446 & 8,070 & 0.856 (0.849--0.862) & 0.794\\
political-bots-2019 & account & 62 & 1,987 & 0.714 (0.660--0.766) & 0.753\\
TwiBot-22 & account, text & 5,522 & 75,303 & 0.699 (0.692--0.707) & 0.594\\
cresci-rtbust-2019 & account & 353 & 340 & 0.675 (0.636--0.715) & 0.608\\
cresci-stock-2018 & account & 7,102 & 6,174 & 0.606 (0.596--0.617) & 0.643\\
TwiBot-20 & account, text & 4,388 & 4,428 & 0.561 (0.550--0.573) & 0.539\\
cresci-2015 & account, text & 559 & 1,731 & 0.527 (0.503--0.551) & 0.138\\
caverlee-2011 & account, text & 13,279 & 17,162 & 0.524 (0.518--0.531) & 0.585\\
gilani-2017 & account & 1,071 & 1,363 & 0.468 (0.446--0.489) & 0.619\\
\bottomrule
\end{tabular}
\begin{tablenotes}[flushleft]\footnotesize\setlength{\labelsep}{0pt}
\item[] References of the releases: caverlee-2011 \citep{lee2011seven}, cresci-2015 \citep{cresci2015fame}, cresci-2017 \citep{cresci2017paradigm}, gilani-2017 \citep{gilani2017bots}, cresci-stock-2018 \citep{cresci2019cashtag}, cresci-rtbust-2019 \citep{mazza2019rtbust}, political-bots-2019 \citep{yang2019arming}, the midterm-2018, botwiki-2019 and verified-2019 sets \citep{yang2020scalable}, TwiBot-20 \citep{feng2021twibot20} and TwiBot-22 \citep{feng2022twibot22}.
\end{tablenotes}
\end{threeparttable}
\end{table}

%% file: sec/06_robustness.tex
\section{Robustness of the Derived Labels}\label{sec:analysis}

The \omni{} forest of the Twitter study is correct for a larger share of accounts than the rule that labeled the forest's training set. The release labels, which \omni{} used for the calibration of the two limits alone, allow the difference to be measured and the conditions of the difference to be tested.

\begin{figure}[H]
\centering
\includegraphics[width=\textwidth]{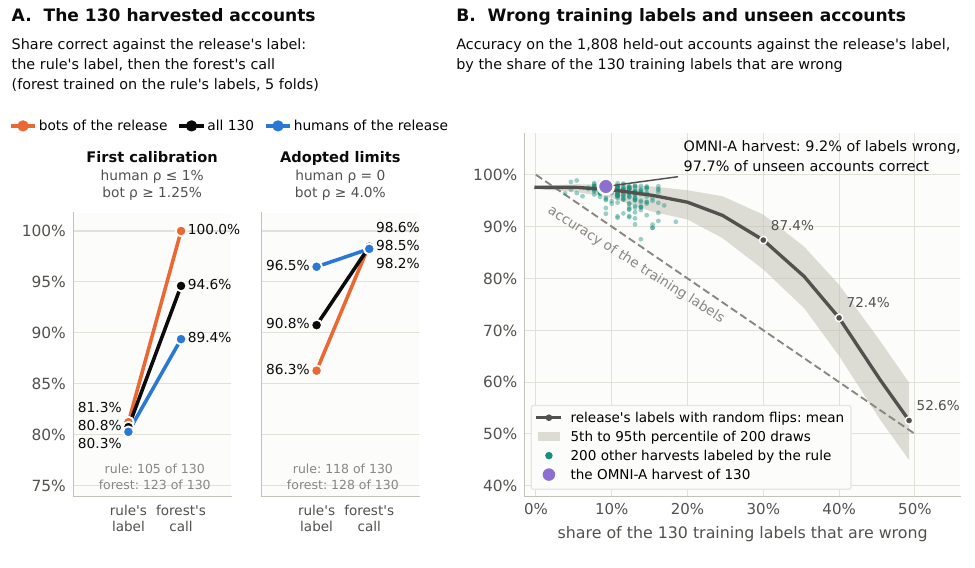}
\caption{Label errors in training and accuracy on unseen accounts. A. Share of the 130 harvested accounts for which the rule's label and the forest's cross-validated call agree with the release, at the first calibration (likely human at $\rho\le 1\%$, likely bot at $\rho\ge 1.25\%$; Appendix~\ref{app:calibration}) and at the adopted limits (likely human at $\rho=0$, likely bot at $\rho\ge 4.0\%$). B. Accuracy on the 1,808 held-out accounts by the share of wrong labels among the 130 training labels, for random flips of the release labels (line and band, with the mean at 30\%, 40\% and 49\%), for the 200 random harvests of Table~\ref{tab:calibration} at the adopted limits (small dots) and for the \omni{} harvest (large dot).\looseness=-1}
\label{fig:noise}
\end{figure}

\headalone{The forest against the rule.}
{\makeatletter\@clubpenalty=\@M\makeatother\clubpenalty=10000 \widowpenalty=10000 %
\begin{itemize}[leftmargin=1.5em,itemsep=2pt,topsep=3pt,parsep=0pt,beginpenalty=10000]
\item On the 130 harvested accounts, the rule's label matches the release label for 118 accounts (90.8\%), and the forest's call in 5-fold cross-validation matches the release label for 128 accounts (98.5\%).
\item The forest is correct for all 12 accounts that the rule mislabels (10 bots labeled likely human and 2 humans labeled likely bot; Figure~\ref{fig:noise}, A) and wrong for 2 accounts that the rule labels correctly (exact McNemar test, two-sided $p=0.013$; \citealp{mcnemar1947note}).
\item Measured against the derived labels, the forest's accuracy is 89.2\% (116 of 130 accounts), 9.2 percentage points below the forest's accuracy against the release labels.
\end{itemize}}

\headalone{Controlled label noise on the 130 training accounts.}
{\makeatletter\@clubpenalty=\@M\makeatother\clubpenalty=10000 \widowpenalty=10000 %
\begin{itemize}[leftmargin=1.5em,itemsep=2pt,topsep=3pt,parsep=0pt,beginpenalty=10000]
\item A forest trained on the same 130 accounts with the release labels attains an accuracy of 97.57\% on the 1,808 held-out accounts, 0.2 percentage points below the 97.73\% of the forest trained on the rule's labels; the two forests differ in 13 calls (Appendix~\ref{app:noise}, Figure~\ref{fig:noise-detail}, A).
\item When the release labels of 10 randomly chosen bots and 2 randomly chosen humans are flipped, which reproduces the number and the class composition of the rule's errors, the mean held-out accuracy over 1,000 draws is 96.9\% (5th to 95th percentile 94.8\% to 98.0\%), a range that contains the 97.7\% of the forest trained on the rule's labels.
\item When the share of wrong labels is varied in equal proportion in the two classes (200 draws per level), the mean held-out accuracy is 97.6\% with no wrong label, 97.1\% at 10\%, 94.7\% at 20\%, 87.4\% at 30\%, 72.4\% at 40\% and 52.6\% at 49\% (Figure~\ref{fig:noise}, B; Figure~\ref{fig:noise-detail}, B): a fall of 2.9 percentage points between 0\% and 20\% wrong labels and of 22.3 percentage points between 20\% and 40\%. The rule's error share in the harvest is 9.2\%.
\end{itemize}}

\headalone{Calibration on split data.}
{\makeatletter\@clubpenalty=\@M\makeatother\clubpenalty=10000 \widowpenalty=10000 %
\begin{itemize}[leftmargin=1.5em,itemsep=2pt,topsep=3pt,parsep=0pt,beginpenalty=10000]
\item The two limits were chosen with the release labels of all scored accounts, which include the accounts that are later held out. The choice of the bot-side limit was therefore repeated on split data. In each of 20 runs the scored accounts were divided at random into two halves, bots and humans separately.
\item On the first half the bot-side limit was chosen among the five limits from 2.5\% to 4.5\% by the share of bots on the bot side; a limit that leaves fewer than 65 likely bots in one of the halves was not considered. On the second half forests were trained on 12 random harvests at the chosen limit and on 12 random harvests at the first calibration, and each forest was evaluated on the accounts of the second half outside the harvest.
\item The limit of 4.0\% was chosen in 13 of the 20 runs, 4.5\% in 5 runs, and 3.0\% and 3.5\% in one run each. On the second half the mean accuracy is 96.1\% at the chosen limit and 95.2\% at the first calibration, a difference of 0.9 percentage points (95\% interval 0.5 to 1.4), and the mean AUC-ROC is 0.995 against 0.989. The AUC-ROC is higher at the chosen limit in all 20 runs, and the accuracy is higher in 15 runs. The interval of the difference is a percentile interval of the mean difference over 5,000 bootstrap resamples of the 20 runs.
\end{itemize}}

\headalone{Further analyses (Appendix~\ref{app:noise}).}
{\makeatletter\@clubpenalty=\@M\makeatother\clubpenalty=10000 \widowpenalty=10000 %
\begin{itemize}[leftmargin=1.5em,itemsep=2pt,topsep=3pt,parsep=0pt,beginpenalty=10000]
\item Alternative harvests: across 200 random draws of the harvest the held-out accuracy has a median of 96.7\% and is 90\% or higher in 197 draws.
\item Indicators that require no label: the cross-validated agreement between the forest and the derived labels of a harvest is 81.5\% for the harvest of the first calibration and 89.2\% for the harvest of the adopted limits.
\end{itemize}}

%% file: sec/07_discussion.tex
\section{Discussion}\label{sec:discussion}

\head{Modularity and platform neutrality.} The text ensemble is the only component of \omni{} that is trained on external labels, and the external labels are labels of texts. The ensemble can therefore be retrained or extended with updated and additional corpora of human-written and machine-generated text as new generators appear, again without a labeled bot account. A retrained ensemble would enter at Step~1, and Steps~2 to~5 would be rerun with the definitions unchanged. The extension has not been run in the present study: the ensemble was trained once on HC3 (58,546 human answers and 26,903 ChatGPT answers) and was tested on text of further generators in one corpus, DAIGT V2. Platform neutrality is shown for two platforms and two bot populations and remains a hypothesis for other platforms and populations.

No dataset of labeled bot accounts enters the training: the text ensemble is trained on a public corpus of human-written and machine-generated text, and the forest is trained on the derived labels alone. With this supervision the forest identified 670 of the 703 registry bots on Reddit (95.3\%) and 917 of the 941 held-out bots on Twitter (97.4\%), with an AUC-ROC of 0.963 and of 0.997 against external labels. The same five steps were run on both platforms. The text ensemble, trained once on HC3, was applied to Reddit comments and to tweets without retraining, and the work specific to Twitter consisted of the field mapping, the two limits of the labeling rule, which were calibrated against the labels of the release, and one refitted forest of 200 trees.

\head{The role of the text classifier.} \citet{yang2024anatomy} report that LLM content classifiers have difficulty discriminating the \fox{} bots from human accounts in the wild. In this study the flagged share alone classifies 79.3\% of the held-out accounts correctly, and the forest informed by the flagged share classifies 97.7\% correctly. Both observations are consistent with the division of labor of \omni{}: the text ensemble supplies the labels, and a model of the account attributes classifies the account. The forest restricted to the 17 account attributes attains an AUC-ROC of 0.994, which indicates that the result does not depend on the text attributes.

\head{What transfers and what is fitted.} Sections~\ref{sec:tw-results} and~\ref{sec:scope} indicate that the procedure of \omni{} transfers between platforms and that a fitted forest remains specific to the population on which the forest was fitted, in line with the cross-domain results of supervised detectors \citep{sayyadiharikandeh2020detection}. The forest of the adopted limits attains an AUC-ROC of 0.883 on cresci-2017 and of 0.856 on midterm-2018 and a mean AUC-ROC of 0.644 over the nine releases that hold both classes on their own. Within \omni{}, the remedy for a new population is to rerun Steps 3 to 5 on the new population. The calibration of the two limits in Step~3 used the labels of the release on \fox{}, and the indicators of Appendix~\ref{app:noise} that require no label have not been tested as the sole basis of a calibration.

\head{Limitations.} B0tRank records accounts that Reddit users identified and reported, a selection that may favor overt automation. The 400 human accounts of the Reddit test set were selected by the criterion $\rho\le 1\%$; the Reddit results therefore describe externally identified bots and humans selected by a linguistic criterion. The Twitter test set carries release labels for both classes and applies no filter on $\rho$. The two limits of the Twitter labeling rule were located with the release labels of the scored accounts, which include the held-out accounts. HC3 was released in January 2023 and holds the answers of one generator, ChatGPT. The ensemble was tested on text of further generators in one corpus, DAIGT V2 (Appendix~\ref{app:ensemble}), which was published in 2023; the recall of the ensemble on the machine-generated essays of DAIGT V2 is 0.687. The ensemble was not tested on labeled text from generators released after 2023.

\section{Conclusion}\label{sec:conclusion}

With \omni{}, account-level bot detectors were trained without labeled bot accounts on two platforms. A comment-level ensemble trained on a public corpus of human and ChatGPT text supplied account labels through the share of an account's texts that the ensemble flags. A random forest trained on the derived labels alone separated externally labeled bots from other accounts with an AUC-ROC of 0.963 and a recall of 0.953 on Reddit and with an AUC-ROC of 0.997 and an accuracy of 97.7\% on Twitter.

On Twitter, the two limits of the labeling rule were calibrated through iterated harvests against the labels of the release, the rule labeled the training accounts with an accuracy of 90.8\%, and the forest was correct for 97.7\% of 1,808 unseen accounts. The rule mislabeled 13.7\% of the bots and 3.5\% of the humans of the harvest, the attributes predicted the mislabeled accounts with an AUC-ROC of 0.526 and of 0.444, the held-out accuracy was 90\% or higher in 197 of 200 alternative harvests, and a bot-side limit chosen on one half of the accounts raised the mean accuracy on the other half by 0.9 percentage points over the first calibration.

The findings are consistent with the reading that \omni{} is modular and platform-neutral in its current iteration: the text ensemble and the definition of the flagged share were transferred from Reddit to Twitter unchanged, the two limits of the labeling rule were recalibrated, the feature families were mapped to the fields of the new platform, and a forest of 200 trees was refitted. \omni{} demonstrates that high-fidelity bot detection can be achieved without reliance on externally labeled bot account datasets, enabling cross-platform scalability and robust generalization to evolving synthetic account behaviors.

\head{Future work: ensemble stacking and overall model enhancement.} A promising next step is to integrate the current study's multiple base classifiers into a unified stacked ensemble metaclassifier \citep{dinga2025praxis}. The stacking metaclassifier integrates the outputs of multiple base-level models, specifically, a logistic regression model trained on TF-IDF features, a multilayer perceptron (MLP) trained on TF-IDF features, and an MLP trained on deep sentence embeddings. Each base model independently predicts the probability that a given text is AI-generated, and these three probability scores become input features for the metaclassifier. The stacking metaclassifier, typically a logistic regression or another MLP, then learns an optimal combination of these probability scores to make a final prediction. This approach potentially improves overall performance by leveraging the complementary strengths of each base model, e.g., capturing both shallow lexical cues and deeper semantic patterns. Stacking has been shown to improve upon a set of separate models by deducing the biases of the individual models with respect to a learning set \citep{wolpert1992stacked}. These results suggest that a stacked metaclassifier could further generalize the detector to catch subtle bot outputs that any single model might miss, ultimately casting a wider net to identify malicious bots without increasing false positives.

\head{Note.} This work derives from the author's doctoral praxis \citep{dinga2025praxis}, defended at The George Washington University on 14 July 2025. The Reddit experiments were completed before the defense. The Twitter study and the analysis of the Twitter study were completed in 2026. The \omni{} code and sharable datasets are available upon request at keith.dinga@gwu.edu.

%% file: sec/A_appendix.tex
\section{The Text Ensemble of Step 1}\label{app:ensemble}

\head{Corpora.} The ensemble is trained on the English portion of the Human--ChatGPT Comparison Corpus (HC3; \citealp{guo2023close}): 24,322 questions with 58,546 human answers and 26,903 ChatGPT answers. Answers of fewer than five words were discarded, and the corpus was split 80/20 with stratification on the label; the test part holds 11,707 human answers and 5,376 ChatGPT answers. DAIGT V2 \citep{thedrcat2023daigt} holds 27,371 human argumentative essays and 17,497 essays generated by language models that include ChatGPT, GPT-4, Claude, Llama~2, Mistral~7B, Falcon~180B, Cohere Command and Google PaLM. DAIGT V2 was withheld from all training and was used as an external unseen test dataset.

\head{Cleaning.} Text was cleaned in two passes. The first pass normalizes whitespace and the spacing around punctuation, repairs split contractions, removes URL placeholder tokens and converts the text to lowercase. The second pass repeats the repairs with further contraction cases and verifies that no placeholder and no split contraction remains. Punctuation is retained because punctuation usage can distinguish the two classes. Every fitted preprocessing choice, including the vocabulary, was made on the training part alone.

\head{Representations.} Each text is represented by two vectors. A TF-IDF vector \citep{rajaraman2011mining,pedregosa2011scikit} covers the 5,000 most frequent unigrams of the training part, with English stop words removed and without stemming or lemmatization; vocabularies of 7,500, 10,000, 20,000 and 40,000 terms gave no gain in accuracy at a higher computational cost. A 384-dimensional sentence embedding is taken from the \texttt{all-MiniLM-L6-v2} Sentence-BERT model \citep{sbert2021allminilm}, a transformer encoder \citep{reimers2019sentence,wang2020minilm}, without fine-tuning.

\head{Learners.} Rather than rely on one model, multiple models were combined to leverage their complementary strengths. The final ensemble consists of three base learners: the logistic regression, the TF--IDF MLP, and the BERT informed sentence embedding MLP. The outputs were weighed against a 0.5 prediction average (higher than 0.5 was identified as machine-generated). The result is an ensemble that, given a new text, generates three probabilities that the text is machine-generated (one from each base model) and then outputs a final prediction. By leveraging multiple algorithms, the ensemble can correct for individual models' biases. The ensemble became the chosen final model for deployment due to its robust performance and efficiency \citep{dinga2025praxis}.

\begin{figure}[H]
\centering
\includegraphics[width=\textwidth]{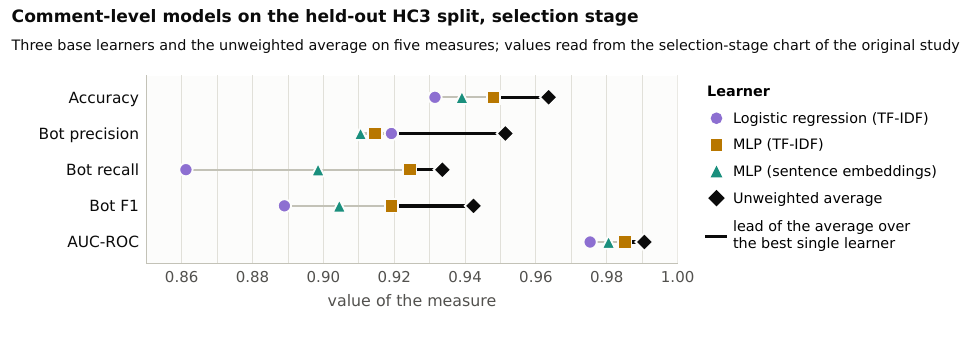}
\caption{Step 1, intermediate comparison: the three base learners and the unweighted average of the three learners on the held-out part of HC3 at the selection stage. The dark segment is the lead of the average over the best single learner. The paragraph on performance gives the final evaluation of the ensemble.}
\label{fig:reddit-models}
\end{figure}

\begingroup\interlinepenalty=10000
\head{Comparison and combination.} Figure~\ref{fig:reddit-models} compares the three learners and the unweighted average of the three learners on the held-out portion. The average exceeds each single learner on all five measures; bot recall lies between 0.86 and 0.92 for the single learners and is 0.93 for the average. The ensemble is therefore defined as the unweighted average of the three probabilities, which has no fitted parameter, and a text is flagged when the average exceeds 0.5.\par\endgroup

\head{Performance.} On the held-out part of HC3 the ensemble attains an AUC-ROC of 0.994: accuracy of 0.965, precision of 0.952, recall of 0.935 and an F1 of 0.944 for the machine-generated class. On DAIGT V2 (Table~\ref{tab:daigt}) the ensemble attains an accuracy of 0.772 and an AUC-ROC of 0.808 and flags 12,029 of the 17,497 machine-generated essays and 4,756 of the 27,371 human essays.

\begin{table}[H]
\centering\small
\caption{DAIGT V2: the comment-level ensemble of Step~1 on the 27,371 human essays and the 17,497 machine-generated essays, none of which was used in training. Precision, recall and F1 are given for each class; the accuracy and the AUC-ROC refer to both classes, and a dash marks a cell to which the measure does not apply.}
\label{tab:daigt}
\begin{tabular}{@{}lrrr@{}}
\toprule
Measure & Human class & Machine-generated class & Both classes\\
\midrule
Precision & 0.805 & 0.717 & ---\\
Recall & 0.826 & 0.687 & ---\\
F1 & 0.816 & 0.702 & ---\\
Essays & 27,371 & 17,497 & 44,868\\
Accuracy & --- & --- & 0.772\\
AUC-ROC & --- & --- & 0.808\\
\bottomrule
\end{tabular}
\end{table}

%% file: sec/B_appendix.tex
\section{The Reddit Study}\label{app:reddit}

\head{Steps 2 and 3: harvesting accounts and deriving labels.} The trained ensemble was applied to Reddit accounts sampled through the Reddit API from subreddits with varied topics. For each account the public comments, posts, and profile metadata were retrieved. To ensure accounts had sufficient activity, accounts with fewer than 50 comments were excluded. The ensemble scored every comment of an account, and the flagged share $\rho$ of the account was computed from the scores.

Accounts with $\rho\ge 15\%$ were harvested as suspected bots and accounts with $\rho\le 1\%$ as the control class of likely humans; accounts with $\rho$ between the two limits were excluded from training. The 15\% limit was derived empirically: 15\% is the average minimum flagged share that the ensemble produced for self-identified Reddit bots (moderator bots). The harvest yielded 62 suspected bots and 57 control accounts, a training set of 119 accounts in which every label is derived from the text ensemble.

\head{Step 4: behavioral features.} For each of the 119 accounts, 26 behavioral features were derived from the account's comments, posts and profile. The derived features, inspired by prior social bot-detection research \citep{ferrara2016rise,varol2017online}, include lexical diversity, readability, repetition, volume and length, topical breadth and posting cadence, together with profile attributes such as account age, posting frequency and karma. Each feature was standardized and checked for multicollinearity before modeling.

\begin{figure}[H]
\centering
\includegraphics[width=\textwidth]{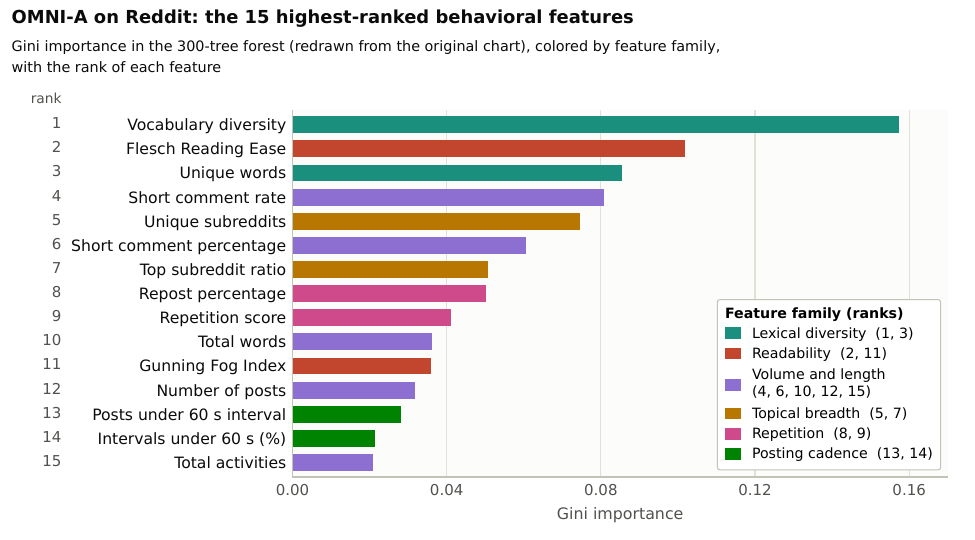}
\caption{Step 5 on Reddit: Gini importance of the 15 highest-ranked features in the forest. The color gives the feature family.}
\label{fig:reddit-importance}
\end{figure}

The 15 features with the highest importance in the fitted forest (Figure~\ref{fig:reddit-importance}) are defined as follows. \emph{Vocabulary diversity} is the number of unique words divided by the total number of words in the account's comments; \emph{unique words} and \emph{total words} are the numerator and the denominator of the ratio. \emph{Flesch Reading Ease} \citep{flesch1948new} and the \emph{Gunning Fog Index} \citep{gunning1952technique} are readability scores of the comment text. The \emph{short comment rate} and the \emph{short comment percentage} give the share of comments of five words or fewer, as a proportion and as a percentage. \emph{Unique subreddits} is the number of subreddits in which the account is active, and the \emph{top subreddit ratio} is the share of the account's activity in the account's most used subreddit. The \emph{repost percentage} is one minus the ratio of distinct comment texts to comments, expressed as a percentage, and the \emph{repetition score} is the share of comments whose text occurs more than once. \emph{Number of posts} counts the account's posts, and \emph{total activities} counts the account's posts and comments. \emph{Posts under 60\,s interval} is the proportion of consecutive comments posted less than 60 seconds apart, and \emph{intervals under 60\,s} is the percentage of all inter-comment intervals below 60 seconds.

\begin{figure}[H]
\centering
\includegraphics[width=\textwidth]{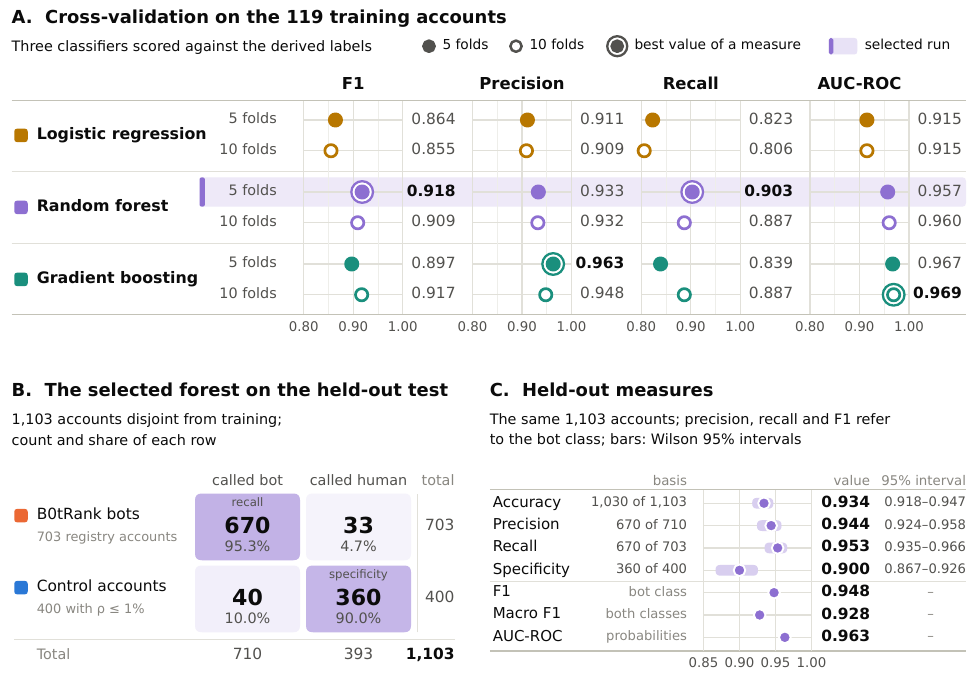}
\caption{The Reddit account-level classifier. A. Cross-validation of three classifiers on the 119 training accounts at 5 folds and at 10 folds; the best value of each measure is in bold with a ring around the marker, and the selected run is shaded. B. Decisions of the selected forest on the 1,103 held-out accounts, with the share of each row and the totals. C. The measures computed from panel~B and from the forest's probabilities, with the counts behind the four proportions and the Wilson 95\% interval \citep{wilson1927probable} of each proportion.}
\label{fig:reddit-account}
\end{figure}

\head{Step 5: the account-level classifier.} Logistic regression, a random forest classifier, and a gradient boosted classifier were trained on the 26 features with the derived labels and compared by 5-fold and 10-fold cross-validation (Figure~\ref{fig:reddit-account}, A). The random forest has 300 trees; the number of trees was fixed after higher and lower settings were tested. Gradient boosting attains the highest AUC-ROC (0.967 at 5 folds and 0.969 at 10 folds) with a 5-fold recall of 0.839. The 5-fold random forest was selected because the purpose of the account-level stage is to detect bots: the recall of 0.903 is the highest of the six runs, with a precision of 0.933 and an AUC-ROC of 0.957.

A decision threshold was then set for each of the 15 highest-ranked features by Youden's $J$ statistic \citep{youden1950index}. The resulting rule set classifies higher vocabulary diversity, fewer unique words, fewer total words and more short comments as bot-like; vocabulary diversity is a type--token ratio, which falls as text length rises.

%% file: sec/C_appendix.tex
\section{Twitter Data and Attributes}\label{app:twitter}

\head{Steps 1 and 2: scoring tweets.} The harvesting procedure of the Reddit study (Appendix~\ref{app:reddit}) was retained, with tweets in place of comments. A tweet is scorable when the tweet is original (retweets are excluded) and at least three characters remain after links, user mentions and the hash sign are removed. An account is scored when the account has at least 50 scorable tweets, the minimum used on Reddit; the scoring window of an account consists of the account's newest scorable tweets, up to a maximum of 200, and a tweet of the scoring window is called a window tweet below. The scoring windows of the 1,938 scored accounts (1,014 bots and 924 humans; Table~\ref{tab:fox}) hold 214,953 tweets.

The ensemble flags 2.57\% of the window tweets of the bots (2,317 of 90,143) and 0.71\% of the window tweets of the humans (890 of 124,810). The median $\rho$ is 2.44\% among bots and 0.51\% among humans, and no tweet is flagged for 9.6\% of the bots and for 48.5\% of the humans (Figure~\ref{fig:tw-rho}, A).

\begin{table}[H]
\centering\small
\caption{\fox{} by source collection: number of accounts, number of accounts with at least 50 scorable tweets, median number of tweets in the scoring window, and composition of the harvest of 130 accounts by derived label.}
\label{tab:fox}
\begin{tabular}{@{}llrrrrr@{}}
\toprule
 & & & & & \multicolumn{2}{c}{In the harvest}\\
\cmidrule(l){6-7}
Source & Release label & Accounts & Scored & Median window & Likely bot & Likely human\\
\midrule
fox8 & bot & 1,140 & 1,014 & 84 & 63 & 10\\
botometer-feedback & human & 284 & 203 & 143 & 0 & 10\\
gilani-17 & human & 285 & 255 & 146 & 1 & 23\\
midterm-2018 & human & 285 & 247 & 132 & 0 & 13\\
varol-icwsm & human & 285 & 219 & 137 & 1 & 9\\
\midrule
All & & 2,279 & 1,938 & & 65 & 65\\
\bottomrule
\end{tabular}
\end{table}

\head{Step 4: attributes.} For each harvested account 28 attributes were extracted: 11 from the text of the scoring window and 17 from the profile and the counts of the account (Table~\ref{tab:mapping}). Ten of the 11 text attributes are counterparts of the 15 highest-ranked Reddit features. Seven of the ten are the same quantities as on Reddit, computed on tweets in place of comments. The two subreddit features are mapped to the hashtag: the number of distinct hashtags in the window, and the share of window tweets that carry the account's most frequent hashtag. The Flesch Reading Ease is derived over the window tweets that Twitter tags as English, with every tweet counted as at least one sentence; the share of window tweets tagged as English is the eleventh text attribute. The two Reddit cadence features have no Twitter counterpart; volume and rate are represented by the status count and by the number of statuses per day. The other account attributes are taken from Twitter's user object: followers, friends, lists, account age and properties of the profile. Account age is measured to the date of the latest tweet in the account's source collection, because the source collections were gathered in different years. The flagged share and every other output of the ensemble are excluded from the attributes.

\begin{table}[H]
\centering\small
\caption{Step 4 on the two platforms: the 15 highest-ranked Reddit features of Figure~\ref{fig:reddit-importance} and the 28 Twitter attributes, by feature family.}
\label{tab:mapping}
\begin{tabularx}{\textwidth}{@{}L{2.45cm}L{4.6cm}Y@{}}
\toprule
Family & Reddit features & Twitter attributes\\
\midrule
Lexical diversity & vocabulary diversity; unique words & vocabulary diversity; unique words\\
Readability & Flesch Reading Ease; Gunning Fog Index & Flesch Reading Ease of English tweets; share of English tweets\\
Repetition & repost percentage; repetition score & repost percentage; repetition score\\
Volume and length & total words; short comment rate; short comment percentage; number of posts; total activities & total words; short tweet rate; short tweet percentage; status count; statuses per day\\
Topical breadth & unique subreddits; top subreddit ratio & unique hashtags; top hashtag ratio\\
Posting cadence & posts under 60\,s interval; intervals under 60\,s & none\\
Profile and network & none among the leading 15 & followers; friends; listed count; followers-to-friends ratio; account age; verified; protected; has description; description length; has URL; has location; screen-name length; name length; share of digits in the screen name; default profile image\\
\bottomrule
\end{tabularx}
\end{table}

\begin{figure}[H]
\centering
\includegraphics[width=\textwidth]{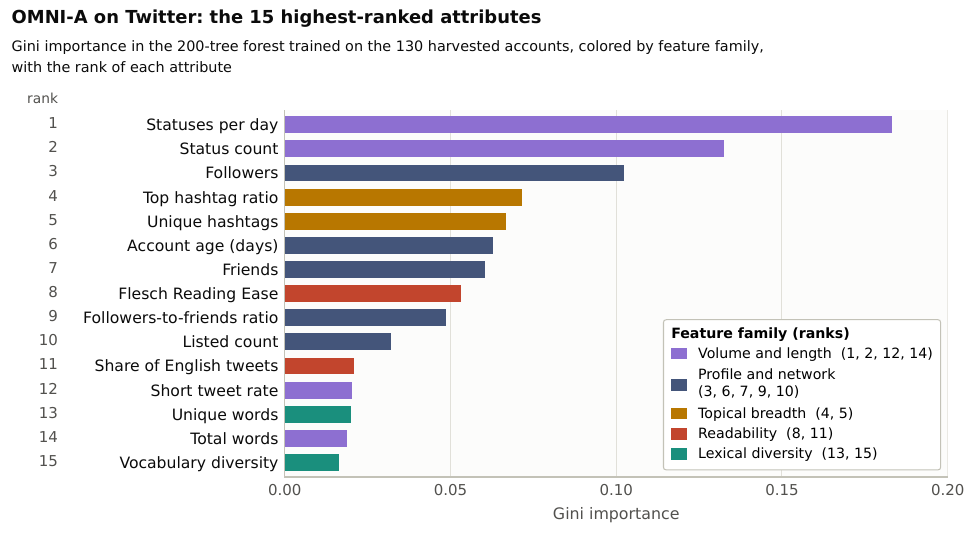}
\caption{Step 5 on Twitter, in the form of Figure~\ref{fig:reddit-importance}: Gini importance of the 15 highest-ranked attributes. Feature families shared with Reddit keep the colors of Figure~\ref{fig:reddit-importance}; profile and network attributes have no Reddit counterpart. The Flesch score is derived from the account's tweets that Twitter tags as English.}
\label{fig:tw-importance}
\end{figure}

\head{Leading attributes and thresholds.} Figure~\ref{fig:tw-importance} gives the 15 highest-ranked attributes. In the harvest, the median number of statuses per day is 0.03 among the likely bots and 3.50 among the likely humans, and the median number of followers is 61 and 873. The Youden threshold of each of the 15 attributes was computed on the 130 accounts and the derived labels by the procedure used on Reddit. The account attributes carry 67.8\% of the forest's importance, and the text attributes carry 32.2\%. The number of statuses per day ranks first. The Flesch Reading Ease, which ranks second on Reddit, ranks eighth on Twitter, and the two hashtag attributes that replace the two subreddit features rank fourth and fifth. Among the held-out accounts, the 924 accounts that satisfy at least 9 of the 15 thresholds comprise 889 of the 941 bots and 35 humans, and all 199 accounts that satisfy 14 or more thresholds are bots.

%% file: sec/D_appendix.tex
\section{Calibration of the Two Limits on Twitter}\label{app:calibration}

The two limits of the rule were calibrated on Twitter in three stages of iterated harvests (Table~\ref{tab:calibration}; Figure~\ref{fig:tw-rho}, B and C). An iteration sets a pair of limits, harvests 65 likely bots and 65 likely humans, trains the forest of Steps~4 and~5 on the harvest and applies the forest to the scored accounts outside the harvest; the numbers of bots and of humans on each side of the rule are read from the release labels.

\head{Stage 1: the limits of the Reddit study.} The initial harvest on \fox{} used the two limits of the Reddit harvest, $\rho\ge 15\%$ for the likely bot and $\rho\le 1\%$ for the likely human. The highest flagged share among the 1,938 scored Twitter accounts is 12.1\%. No account reaches the bot-side limit of 15\%, and the initial harvest returned no likely bot; 809 accounts lie at or below the human-side limit of 1\% (653 humans and 156 bots).

\head{Stage 2: the first calibration.} The human-side limit was kept at 1\%. The bot-side limit was recalibrated through iterative trials in which the thresholds were raised and lowered, with the maximum of 12.1\% taken into consideration. The pair $\rho\le 1\%$ and $\rho\ge 1.25\%$ is called the first calibration below. Under the first calibration 1,019 accounts lie on the bot side, and 80.8\% of the 1,019 accounts are bots; the other 196 accounts are humans with the likely-bot label, the false positives of the rule.

\head{Stage 3: a human-side limit of zero and a stepped bot-side limit.} The third stage was directed at the false labels of the rule. The ensemble flags no tweet of 545 of the 1,938 scored accounts (28.1\%). Of the 545 accounts with $\rho=0$, 448 are humans (82.2\%). The human-side limit was therefore lowered from 1\% to $\rho=0$, which reserves the likely-human label for accounts without a flagged tweet; the number of bots with the likely-human label falls from 156 to 97, the smallest number that a limit on $\rho$ allows. With the human-side limit at $\rho=0$, the bot-side limit was raised from 2.5\% to 4.5\% in steps of 0.5 percentage points, and the harvest was repeated at each step. The number of false positives of the rule falls from 196 under the first calibration to 47 at a limit of 2.5\%, 29 at 3.0\%, 17 at 3.5\%, 10 at 4.0\% and 7 at 4.5\%. The share of bots on the bot side rises to 91.4\% at a limit of 2.5\% and to 95.1\% at 4.0\% and is 94.8\% at 4.5\%. The accuracy of the \omni{} harvest on the accounts outside the harvest rises from 94.9\% at 2.5\% to 97.7\% at 4.0\% and falls to 96.6\% at 4.5\%. At a bot-side limit of 5.0\%, 85 accounts remain on the bot side (95.3\% bots), and the \omni{} harvest attains an accuracy of 94.6\%.

\begin{table}[H]
\centering\small
\caption{The three stages of the calibration on Twitter. For each pair of limits: the number of accounts on the bot side of the rule and the share of bots among the accounts on the bot side, read from the release labels; the accuracy and the AUC-ROC on the scored accounts outside the harvest for the \omni{} harvest (the first 65 likely bots and the first 65 likely humans in the scan order); and the median accuracy (5th to 95th percentile) and the median AUC-ROC of 200 random harvests of 65 likely bots and 65 likely humans. The pair of Stage~1 leaves no account on the bot side, and no harvest exists. The pair $\rho=0$ and $\rho\ge 4.0\%$ was adopted. The highest value of each column of results is in bold.}
\label{tab:calibration}
\setlength{\tabcolsep}{5pt}
\begin{tabular}{@{}llrrrrlr@{}}
\toprule
 & & \multicolumn{2}{c}{Bot side of the rule} & \multicolumn{2}{c}{\omni{} harvest} & \multicolumn{2}{c}{200 random harvests}\\
\cmidrule(lr){3-4}\cmidrule(lr){5-6}\cmidrule(l){7-8}
Likely human & Likely bot & Accounts & Bots & Accuracy & AUC-ROC & Median accuracy & Median AUC-ROC\\
\midrule
\multicolumn{8}{@{}l}{\emph{Stage 1: the limits of the Reddit study}}\\
$\rho\le 1\%$ & $\rho\ge 15\%$ & 0 & --- & --- & --- & --- & ---\\
\multicolumn{8}{@{}l}{\emph{Stage 2: the first calibration}}\\
$\rho\le 1\%$ & $\rho\ge 1.25\%$ & 1,019 & 80.8\% & 95.9\% & 0.994 & 95.3\% (90.5--97.6) & 0.991\\
\multicolumn{8}{@{}l}{\emph{Stage 3: human-side limit of zero, bot-side limit raised in steps of 0.5 percentage points}}\\
$\rho=0$ & $\rho\ge 2.5\%$ & 545 & 91.4\% & 94.9\% & 0.990 & 96.6\% (92.9--98.2) & 0.995\\
$\rho=0$ & $\rho\ge 3.0\%$ & 409 & 92.9\% & 95.6\% & 0.991 & 97.0\% (93.9--98.3) & \textbf{0.996}\\
$\rho=0$ & $\rho\ge 3.5\%$ & 281 & 94.0\% & 97.6\% & 0.995 & \textbf{97.1\%} (93.6--98.3) & \textbf{0.996}\\
$\rho=0$ & $\rho\ge 4.0\%$ & 205 & \textbf{95.1\%} & \textbf{97.7\%} & \textbf{0.997} & 96.7\% (92.0--98.2) & \textbf{0.996}\\
$\rho=0$ & $\rho\ge 4.5\%$ & 135 & 94.8\% & 96.6\% & 0.993 & 96.0\% (91.2--97.9) & \textbf{0.996}\\
\bottomrule
\end{tabular}
\end{table}

%% file: sec/E_appendix.tex
\section{Further Analyses of the Derived Labels}\label{app:noise}

\headalone{Structure of the rule's errors.}
{\makeatletter\@clubpenalty=\@M\makeatother\clubpenalty=10000 \widowpenalty=10000 %
\begin{itemize}[leftmargin=1.5em,itemsep=2pt,topsep=3pt,parsep=0pt,beginpenalty=10000]
\item In the harvest the rule mislabels 13.7\% of the bots (10 of 73) and 3.5\% of the humans (2 of 57). Over the 750 accounts that the rule labels, the rule mislabels 33.2\% of the bots (97 of 292, the bots without a flagged tweet) and 2.2\% of the humans (10 of 458); the four rates are below one half.
\item A forest was trained to predict the event ``the rule's label is wrong'' from the 28 attributes, separately within each class and with 5-fold cross-validation over the 750 labeled accounts. The error-predicting forest attains an AUC-ROC of 0.526 among bots (95\% interval 0.456 to 0.593) and of 0.444 among humans (95\% interval 0.290 to 0.593; 10 mislabeled humans). The two intervals are percentile intervals of 1,000 bootstrap resamples of the labeled accounts of each class.
\end{itemize}}

\headalone{Alternative harvests.}
{\makeatletter\@clubpenalty=\@M\makeatother\clubpenalty=10000 \widowpenalty=10000 %
\begin{itemize}[leftmargin=1.5em,itemsep=2pt,topsep=3pt,parsep=0pt,beginpenalty=10000]
\item The harvest is one draw of 65 likely bots and 65 likely humans from the 205 likely bots and the 545 likely humans that the rule labels. For the 200 random draws of Table~\ref{tab:calibration}, a forest was trained on each draw and evaluated on the scored accounts outside the draw. Across the 200 draws the share of correct labels ranges from 81.5\% to 96.2\%, and the held-out accuracy has a median of 96.7\% (5th to 95th percentile 92.0\% to 98.2\%; minimum 87.6\%) and is 90\% or higher in 197 draws (Figure~\ref{fig:noise}, B).
\end{itemize}}

\headalone{Indicators that require no label.}\label{sec:labelfree}
{\makeatletter\@clubpenalty=\@M\makeatother\clubpenalty=10000 \widowpenalty=10000 %
\begin{itemize}[leftmargin=1.5em,itemsep=2pt,topsep=3pt,parsep=0pt,beginpenalty=10000]
\item Two quantities that require no label move with the calibration. First, the cross-validated agreement between the forest and the derived labels of a harvest is 81.5\% for the harvest of the first calibration and 89.2\% for the harvest of the adopted limits, the highest value of the six pairs with a harvest in Table~\ref{tab:calibration}; over 60 random harvests per pair the median agreement is 77.7\% at the first calibration and between 85.4\% and 86.9\% at the five pairs with $\rho=0$.
\item Second, a rank-based harvest requires no limit: the 65 scored accounts with the highest $\rho$ are taken as likely bots, and 65 accounts drawn at random from the accounts with $\rho=0$ are taken as likely humans. Of the 65 accounts with the highest $\rho$, 62 are bots. Over 200 draws of the likely humans, the forests of the rank-based harvest are correct for a median of 91.9\% of the scored accounts outside the respective training set, and the cut on $\rho$ with the largest Youden's $J$ against the calls of the forest equals 1.25\%, the bot-side limit of the first calibration, in 171 of the 200 draws.\looseness=-1 %
\end{itemize}}

\begin{figure}[H]
\centering
\includegraphics[width=\textwidth]{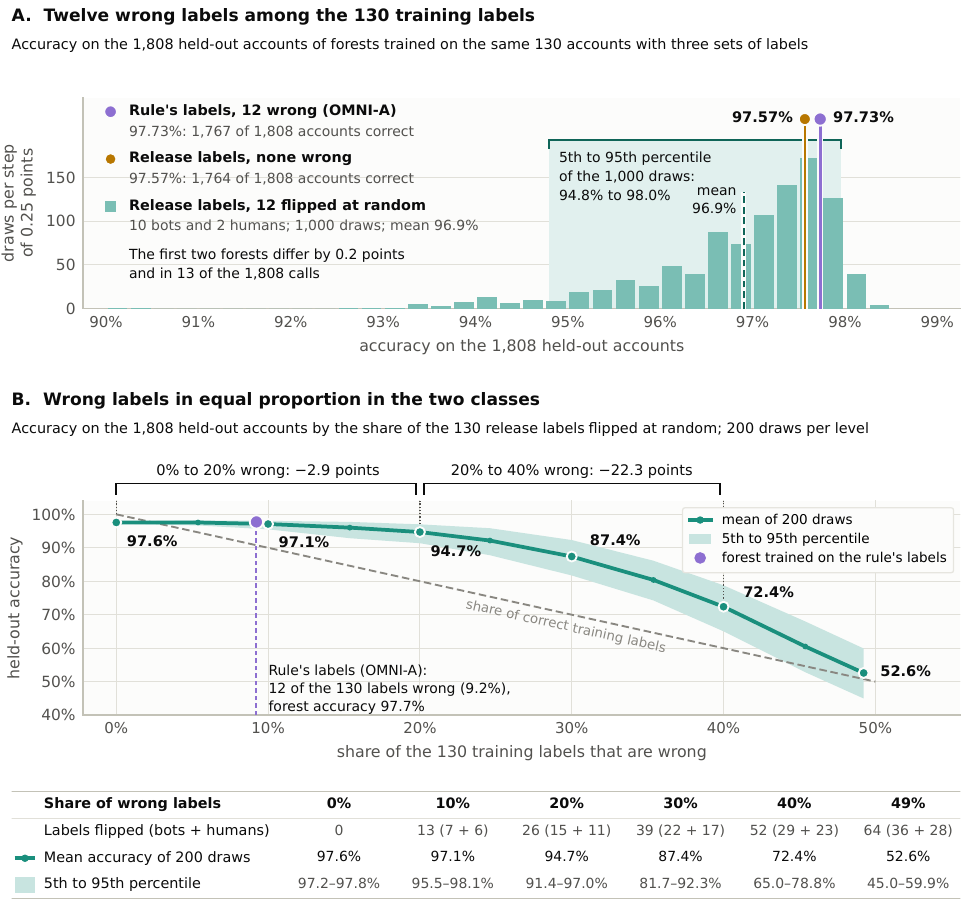}
\caption{Controlled label noise on the 130 training accounts. A. Accuracy on the 1,808 held-out accounts of the forest trained on the rule's labels (12 of 130 wrong), of the forest trained on the release labels, and of 1,000 forests trained on release labels with 10 randomly chosen bots and 2 randomly chosen humans flipped, the number and class composition of the rule's errors. B. Held-out accuracy when a share of the release labels is flipped at random in equal proportion in the two classes (200 draws per level): mean and 5th to 95th percentile. The dashed line is the share of correct training labels, and the table lists the six levels.}
\label{fig:noise-detail}
\end{figure}

%% file: sec/F_appendix.tex
\section{Published Results on fox8-23}\label{app:published}

Table~\ref{tab:published} places \omni{}, the Twitter forest of Section~\ref{sec:tw-results}, beside the results that eight sources report on \fox{}. The first part of Table~\ref{tab:published} holds the methods trained without the bot and human labels of \fox{}, and the second part holds the methods trained with the bot and human labels of \fox{}. Table~\ref{tab:published} holds 49 published rows, 28 in the first part and 21 in the second part, and two rows of \omni{}, one for the 1,808 held-out accounts and one for the whole release of 2,279 accounts. Notes~$a$ to~$i$ of the first part of Table~\ref{tab:published} and notes~$j$ and~$k$ of the second part, listed below, give details of the rows, by source of the values; in the notes, ``the source'' is the work that reports the values, and ``the reference'' is the work of the superscript number of the row. On the 1,808 held-out accounts \omni{} has the highest accuracy (0.9773), precision (0.9818), recall (0.9745) and F1 (0.9781) of the first part.

Figure~\ref{fig:published-auc} orders the 13 rows of Table~\ref{tab:published} that carry an AUC-ROC from the highest to the lowest value: the two rows of \omni{}, the nine detectors of \citet{trokhymovych2026adversarial}, TRACE-Bot and POLAR \citep{bento2026polar}. \omni{} on the 1,808 held-out accounts has the highest AUC-ROC of the 13 rows, 0.9967 (95\% interval 0.9944 to 0.9984). The AUC-ROC of TRACE-Bot in the hyperparameter study of \citet{wang2026tracebot} is 0.9966; the difference of 0.0001 between \omni{} and TRACE-Bot lies within the 95\% interval of \omni{}. The highest AUC-ROC of the nine detectors of \citet{trokhymovych2026adversarial} is 0.989, reported for the classifier TC (mBERT); the AUC-ROC of POLAR is 0.961 (95\% interval 0.952 to 0.970), and the AUC-ROC of \omni{} over the whole release of 2,279 accounts is 0.9888.

\headalone{Notes of Table~\ref{tab:published}.}
{\makeatletter\@clubpenalty=\@M\makeatother\clubpenalty=10000 \widowpenalty=10000 %
\begin{itemize}[leftmargin=1.5em,itemsep=2pt,topsep=3pt,parsep=0pt]
\item[$a$] The two limits of the labeling rule of \omni{} were located with the release labels (Section~\ref{sec:tw-harvest}).
\item[$b$] Table~\ref{tab:tw-heldout} holds the specificity and the MCC of \omni{} on the 1,808 held-out accounts.
\item[$c$] Classifier trained by the authors of the source. The source cites \citet{devlin2019bert} for mBERT, \citet{conneau2020unsupervised} for XLM-RoBERTa, \citet{gemmateam2025gemma3} for Gemma~3, and \citet{lee2023lftk} and \citet{dorogush2017fighting} for the features and the gradient boosting of LFC.
\item[$d$] Classifier based on XLM-RoBERTa and trained on the MultiSocial dataset; the reference is the work that the source cites for the dataset.
\item[$e$] Table~5 of version~1 of the source (arXiv:2603.27928v1) lists 1,140 bot accounts and 285 human accounts of \fox{} for the evaluation.
\item[$f$] Baseline configured by the authors of the source. The source cites \citet{yang2020scalable} for the four classical classifiers and \citet{liu2019roberta} and \citet{qiao2025botsim} for the three neural baselines, MLP, RoBERTa and MLP + RoBERTa, and names no work for GPT-5.4-nano.
\item[$g$] F1 at a threshold of 52.7 on the score of the classifier, the threshold with the highest F1 on the release. The source applies Botometer \citep{yang2022botometer} and GPTZero to the bot accounts of the release: Figure~6 of the source prints a recall of 0.04 for the overall Botometer score at a threshold of 2.5, and the source prints no numerical value of the five measures for GPTZero.
\item[$h$] Nearest-neighbor vote of BotHash with a labeled reference set from a second dataset and \fox{} as the test set. Table~5 of the source holds the best experiment of BotHash for each pair of datasets.
\item[$i$] Row of Table~3 of the source for the value 2 of the classification parameter; Table~3 of the source holds the values 1 to 4 of the parameter.
\item[$j$] Accuracy, F1 and AUC-ROC that Section~IV.G of the source, the hyperparameter study, reports as the optimal performance on \fox{}. Table~II of the source, which holds the four values of the row TRACE-Bot, has no column for the AUC-ROC.
\item[$k$] Accuracy and F1 of BotHash equal the values of Table~2 of the source for a random split into 70\% (reference set) and 30\% (test set); Table~3 of the source adds precision and recall and holds the three other methods.
\end{itemize}}